# A prevention–repair framework for individual chicken tracking using adaptive detection selection and dynamic identity reconnection

**Taiping Liu[a]; Guolong Zhang[b]; Guiping Hu[a]; Jiaqing Guo[b]; Zeyuan Song[c]; Yingfan Xu[d]; Lizhi Wang[a,*]**

[a] Department of Systems Engineering and Operations Research, George Mason University, Fairfax, Virginia 22030, United States

[b] Department of Animal and Food Sciences, Oklahoma State University, Stillwater, Oklahoma 74078, United States

[c] Department of Mathematics, Lehigh University, Bethlehem, Pennsylvania 18015, United States

[d] School of Industrial Engineering and Management, Oklahoma State University, Stillwater, Oklahoma 74078, United States

*Corresponding author: Lizhi Wang, Department of Bioengineering, Department of Systems Engineering and Operations Research, George Mason University, Fairfax, Virginia 22030, United States; lwang51@gmu.edu

## Highlights

- ADS filters surplus detections using a count inferred from recent frames.
- DIR links young tracks to stored identities using endpoint distance.
- Combined IDF1 improved in all 24 pipeline–video pairs in six fixed groups.
- Both modules work without a preset flock size or appearance features.
- ADS and DIR together reduced observed ID switches by 74% across six videos.

## Abstract

Duplicate detections can start spurious tracks, while missed detections can fragment a chicken’s trajectory. We developed a prevention–repair framework that addresses both problems without changing the tracker’s association rules. Before association, adaptive detection selection (ADS) estimates a target count from recent detections and uses displacement and confidence to filter surplus boxes. After association, dynamic identity reconnection (DIR) maintains a pool of persistent track IDs and links new fragments to inactive tracks by endpoint distance. The target count and pool membership adapt online while all thresholds remain fixed. Neither module requires a preset flock size or appearance features. We evaluated four tracking pipelines on six overhead videos, each showing a different pen with 15 unmarked chickens. In each recording, we scored 61 images sampled 10 s apart over a 10-min window. Combining ADS and DIR improved the identity F1 score (IDF1) in all 24 pipeline–video pairs. Mean IDF1 rose from 0.6728 to 0.8802, and the total number of observed ID switches fell by 74%, from 1,018 to 263. In eight additional 3-min clips, the mean IDF1 gain across three trackers remained close to 4.05 percentage points at sampling intervals of 1, 2, 5 and 10 s.

## 1. Introduction

Video-based estimates of movement, resting, resource use, and social proximity can support health and welfare assessment in precision livestock farming [1, 2]. These measurements require a continuous record for each animal. A detector may correctly locate a chicken in many frames while the tracker assigns those observations to several identities. The resulting fragments interrupt the individual record and can distort measurements accumulated along the trajectory.

Unmarked chickens of the same age have similar appearance, overlap frequently, change posture, and disappear behind neighboring birds or pen equipment. Occlusion and close contact are documented sources of fragmentation in chicken tracking [3]. A surplus detection, such as a wing or duplicate box, can create a false trajectory that competes with a valid identity. A missed detection or failed association can interrupt a valid trajectory, after which the same bird receives a new identity. Both pathways can turn a brief observation error into a persistent identity error.

Existing approaches address different parts of this pipeline. DeepSORT adds appearance information to motion-based association [4], ByteTrack recovers trajectories using lower-confidence detections [5], and BoT-SORT refines motion and association [6]. Poultry studies have also developed improved tracking pipelines and visual re-identification models [7, 8]. We examine whether temporal evidence already available in a livestock video can further improve identity continuity without replacing the detector or rewriting the tracker’s association rules.

Recent trackers use richer cues to maintain identities through crowding and occlusion. LightTrack-ReID retains recent appearance embeddings [9], and TraceNet models relationships among objects in a graph [10]. ProbFlow-Net conditions association on optical flow, detection uncertainty and temporal feature reliability [11]. HAMOT combines graph-based association with density-aware recovery after occlusion [12]. STRACK targets small objects in low light and smooths over missed detections [13]. In poultry, DeepBroilerTrack combines evidence from multiple cameras in a shared overhead view [14]. We ask how well a tracker can distinguish similar-looking birds using one overhead view per pen.

A nearly constant number of detections can help flag a duplicate, and a long track can supply an identity to reuse after a gap. Both signals can be misleading. A detector can repeatedly miss a bird, and a duplicate track can persist. We therefore specify when each intervention can act and examine what it changes.

We tested adaptive detection selection (ADS) before association and dynamic identity reconnection (DIR) afterward. We use “adaptive” in a narrow sense. The estimated count and the set of remembered identities change with the observations, while the sampling interval, thresholds and assignment weights stay fixed. Neither module requires the flock size as input. We asked how each module, alone and in combination, affects identity consistency across four tracking pipelines.

We examined three aspects of this design.

1. ADS estimates how many boxes to retain from repeated counts. It uses the preceding frame’s retained locations to select among surplus candidates. It cannot supply missing detections.
2. DIR uses track age to decide which identities to remember. It assigns eligible fragments to inactive identities by endpoint distance, regardless of numerical ID order.
3. We compared both interventions across DeepSORT-HBB, DeepSORT-OBB, ByteTrack and BoT-SORT. We then varied the evaluation interval in additional recordings and examined the individual decisions behind changes in aggregate scores.

Horizontal bounding boxes (HBBs) follow the image axes. Oriented bounding boxes (OBBs) can rotate with a bird’s body. We tested both geometries in DeepSORT and evaluated appearance-based re-identification (ReID) separately. The primary experiment involved six fixed groups of 15 birds. None of the experiments tested arrivals or departures.

# 2. Related work

## 2.1 Individual poultry tracking

Tracking-by-detection commonly separates object localization from temporal association. SORT combines Kalman prediction, intersection-over-union (IoU), and Hungarian assignment [15, 16, 17, 18]. DeepSORT adds a learned appearance descriptor and a matching cascade [4]. ByteTrack retains low-confidence detections for a second association stage rather than discarding them before tracking [5]. BoT-SORT builds on confidence-stratified association and revises the motion state, while optionally adding camera-motion compensation and appearance fusion [6].

Bhujel et al. [19] identified limited diversity in annotated datasets and missing contextual metadata as barriers to developing and evaluating livestock vision models. High flock density, overlapping bodies, and changes in posture can impair chicken segmentation with the Segment Anything Model [20]. Comparable tracking-by-detection systems have been developed for other livestock, including individual pigs in farm video [21], but species geometry, group density, appearance homogeneity, facilities, and occlusion patterns remain application-specific.

Neethirajan [22] developed ChickTrack, combining YOLOv5 detection and Kalman-filter-based tracking to measure individual chickens' movement paths and travel distances. Using overhead video of group-housed, cage-free laying hens, Siriani et al. [23] combined YOLOv8 with BoT-SORT to distinguish running, exploring, and resting behavior from movement trajectories.

Doornweerd et al. [3] evaluated SORT for unmarked chickens and quantified fragmentation around occlusion and close contact. Li et al. [7] combined detection, feature extraction, kinematics-aware classification, and a modified ByteTrack pipeline in a production-oriented study. Kern et al. [8] developed data and models for visual chicken re-identification. These studies support the use of temporal association and appearance in chicken tracking while showing the limits of transferring generic pedestrian-tracking assumptions to dense poultry scenes.

MOTA combines false positives, false negatives, and identity switches [24], whereas IDF1 measures the consistency of predicted-to-ground-truth identity correspondence over the evaluated sequence [25]. Accurate localization can coexist with fragmented identities. We therefore use IDF1 and the identity-switch count to evaluate identity continuity directly, because behavioral endpoints accumulate along individual trajectories.

## 2.2 Geometry, appearance, and association failure

Top-view chickens are elongated and rotate freely. An HBB is aligned with the image axes and may include litter or neighboring birds, whereas an OBB follows body orientation more closely. Changes in angle and rotated overlap can also destabilize associations. Livestock studies have demonstrated feasible oriented tracking with different motion and association designs [26, 27, 28]. Testing both geometries allows us to assess whether ADS and DIR improve identity continuity with axis-aligned and angle-aware association.

Appearance features can help after an occlusion, although unmarked white chickens offer few persistent visual cues. OSNet aggregates features across multiple receptive fields [29]. We evaluated OSNet as a separate comparator in both DeepSORT geometries. We did not combine ReID with ADS or DIR.

## 2.3 Temporal evidence beyond native association

Detection selection and identity reconnection operate outside the native matcher’s measurement-to-track association. ADS uses short-term observation memory to select current detections when their count exceeds an established temporal reference. DIR uses longer-lived identity memory to determine whether a newly assigned identity should continue with an older trajectory.

The modules can be added around native association without replacing appearance learning or confidence-stratified matching. ADS preserves the selected candidates’ confidence values for the native matcher. DIR applies explicit eligibility and spatial rules to existing track fragments without learning an appearance embedding. Hungarian assignment is an established component [17, 18]. We use adaptive state to define the candidate sets and assignment cardinality, combining interventions before and after native associations.

# 3. Materials and methods

## 3.1 Animals, recordings and evaluation design

A total of 90 male Cobb chicks were obtained from Cobb-Vantress Hatchery (Siloam Springs, Arkansas, United States) and housed under standard Cobb-Vantress management guidelines in an environmentally controlled room. Each of the six 1 m × 1 m floor pens contained 15 unmarked white chickens. We recorded the birds at 15 days of age. In each of three experimental rounds, two fixed visible/thermal cameras recorded two pens simultaneously. We mounted one camera 150 cm above each pen. We analyzed each pen separately using only its 2336 × 1752 RGB stream at 30 frames per second. The dataset comprised six videos (V1–V6), one from each of the six pens. No bird appeared in more than one group.

We annotated 61 images at 10-s intervals over a 10-min window in each recording using X-AnyLabeling v3.3.10 [30]. We assigned each visible chicken an OBB and a persistent ID within its video, then derived the HBB from the OBB. Fully occluded birds retained their reference IDs with a negative visibility flag. We excluded invisible instances from detector training and scored tracking only at the annotated times.

For detector training, visible identities collapsed into one chicken class. OBB training preserved center, side lengths, and orientation; HBB training used the axis-aligned rectangle enclosing the same visible chicken. Identity labels were retained separately for tracking evaluation.

In each fold, we fitted the detector on five videos and used the remaining video for detector validation and tracking evaluation (Table 1). Tracking used the final detector checkpoint. The video from the other pen in the same round was always in the training set. Any two folds shared four of their five training videos. We therefore report paired results by video without assuming that folds are independent.

**Table 1. Leave-one-video-out design. The held-out video also served for detector validation.**

| Fold | Held-out video | Training videos |
| --- | --- | --- |
| 1 | V1 | V2–V6 |
| 2 | V2 | V1, V3–V6 |
| 3 | V3 | V1–V2, V4–V6 |
| 4 | V4 | V1–V3, V5–V6 |
| 5 | V5 | V1–V4, V6 |
| 6 | V6 | V1–V5 |

## 3.2 Observed tracking failure mechanisms

An identity switch divides or exchanges the longitudinal record used to calculate movement, resting, space use, and proximity. Six recurring mechanisms were observed: association ambiguity in a dense cluster; complete detection loss during crowding; a surplus detection caused by an extended wing or unusual posture; a short detection gap near pen equipment; prolonged multi-chicken occlusion; and an OBB association break caused by a large change in angle, dimensions, or rotated overlap.

Figure 1 illustrates the failure modes motivating the algorithms. These examples were selected for explanation and were not systematically sampled or used as independent experimental units. Detailed panel descriptions are provided in Section 4.5.

Numbers displayed in the tracking images are tracker-assigned IDs, not bird counts or the ground-truth identities used for evaluation. A tracker creates a new ID when it starts a trajectory. Repeated fragmentation or false detections can therefore produce IDs above 90 even though each primary video showed only 15 birds. These numerical labels should not be interpreted as additional animals.

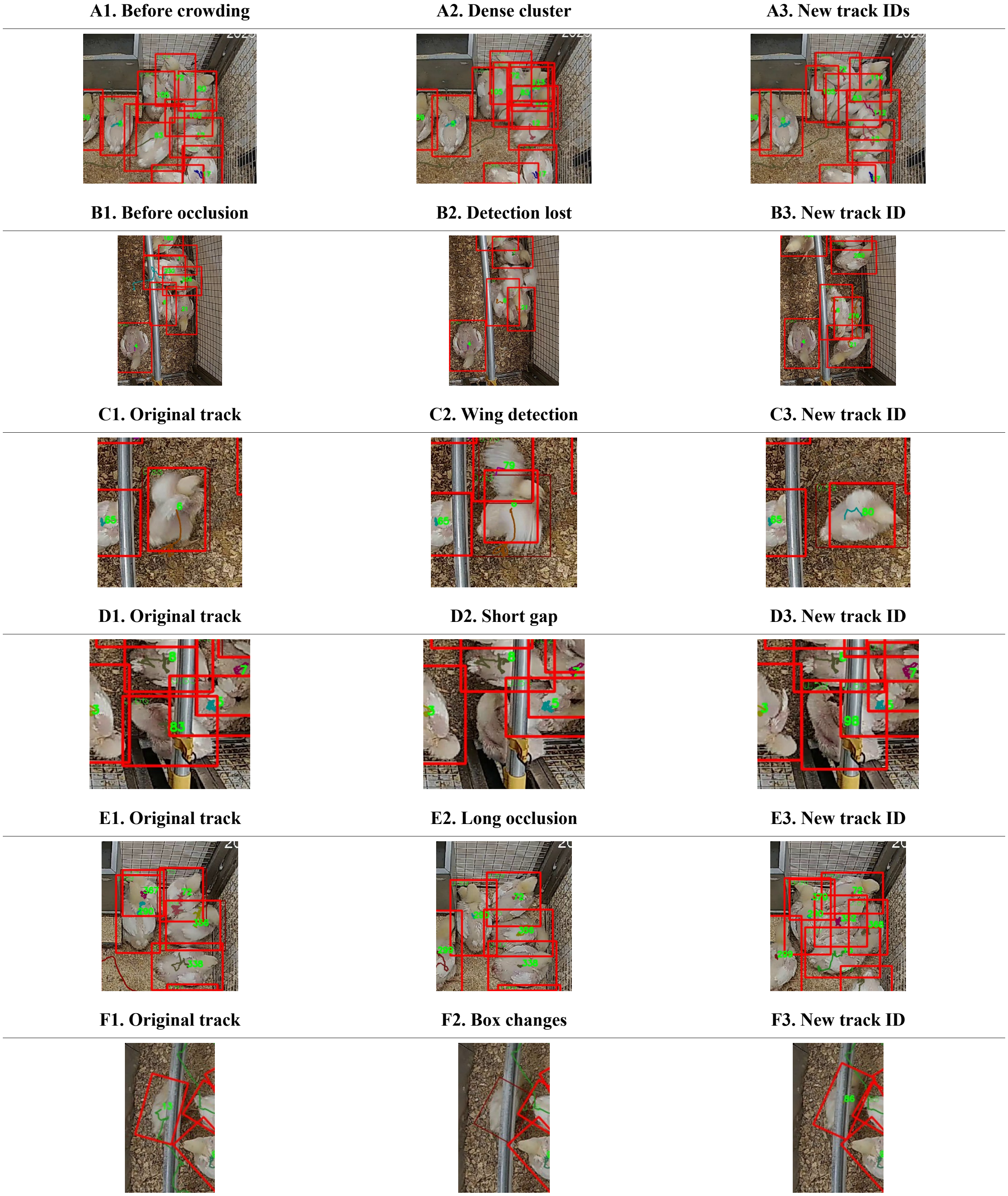

**Figure 1. Representative failure mechanisms in unoptimized chicken tracking. Rows A–F show crowding-related association ambiguity, crowding-related detection loss, a surplus detection, a short detection gap, prolonged occlusion, and OBB association failure. Columns 1–3 show the event progression. Numbers are tracker-assigned IDs, not bird counts. Panel interpretation is provided in Section 4.5.**

## 3.3 Detector and tracker pipelines

Fold-specific YOLO11m HBB and YOLO11m-OBB detectors were trained with Ultralytics 8.4.56 [31]. Common settings were image size 1280, 100 epochs, batch size 14, SGD, initial learning rate 0.01, final learning-rate fraction 0.01, momentum 0.937, weight decay 0.0005, three warm-up epochs, early-stopping patience 9999, and seed 0. Common augmentation settings included translation 0.10, scale 0.50, horizontal- and vertical-flip probabilities 0.50, and mosaic probability 0.70. Full-plane rotation (180°) was enabled for OBB training; the recorded HBB training configuration used 0° rotation.

All detectors used a confidence cutoff of 0.25 and a non-maximum suppression IoU threshold of 0.80. After any ADS filtering, both DeepSORT variants passed only scores above 0.30 to association. DeepSORT [4] used a maximum age of 30 frames, confirmation after three detections and a maximum IoU distance of 0.70. We disabled ReID at baseline and tested it separately with a maximum cosine distance of 0.20 and a feature budget of 100. ByteTrack and BoT-SORT [5, 6] used high, low and new-track thresholds of 0.25, 0.10 and 0.25, a 300-frame buffer, a match threshold of 0.80 and score fusion. The detector cutoff left no boxes in the low-score interval ($0.10 < \text{score} < 0.25$). BoT-SORT ReID was disabled.

DeepSORT-OBB used the observation

$$\boldsymbol{z}_t = [c_x, c_y, w, h, \theta]^T \tag{1}$$

and constant-velocity state

$$\boldsymbol{x}_t = [c_x, c_y, w, h, \theta, v_{c_x}, v_{c_y}, v_w, v_h, v_\theta]^T. \tag{2}$$

Angular innovations were wrapped to $[-\pi, \pi)$ before Kalman correction and motion gating. Predicted tracks and detections were converted to rotated rectangles, and the geometric assignment cost was one minus rotated IoU. With ReID active, confirmed tracks first entered cosine-distance cascade matching subject to five-dimensional motion gating; remaining eligible tracks entered rotated-IoU matching.

## 3.4 Prevention–repair architecture and module interfaces

The processing order is detector output, ADS, native tracker update, and DIR (Figure 2). ADS receives current candidate boxes and confidence scores, updates its count state, and returns a subset of the candidates. The native tracker then performs its ordinary association, missed-track handling, and new-track initiation. DIR receives those updated tracks, maintains the identity pool, and attempts to reconnect eligible fragments after native associations have had an opportunity to recover their identities.

The modules are independently switchable and require no appearance features. With ADS disabled, all detector candidates reach the native tracker; with DIR disabled, the native identities are retained. With both enabled, ADS changes the observations entering association and DIR changes eligible identity assignments afterward. The native association rules are unchanged, but their inputs and subsequent track histories can change. The two modules are therefore separable interventions, not statistically independent processes.

Only the count target, selected detections and identity records change online. The same rules use centers and confidence scores for ADS and track ages, detection status and stored centers for DIR. The implementations differ in their track containers, age counters and history updates. We retained those differences in the comparisons. In particular, the DeepSORT-HBB implementation with ADS alone handled deletion of marked tracks differently from its baseline. Its contrast includes that difference.

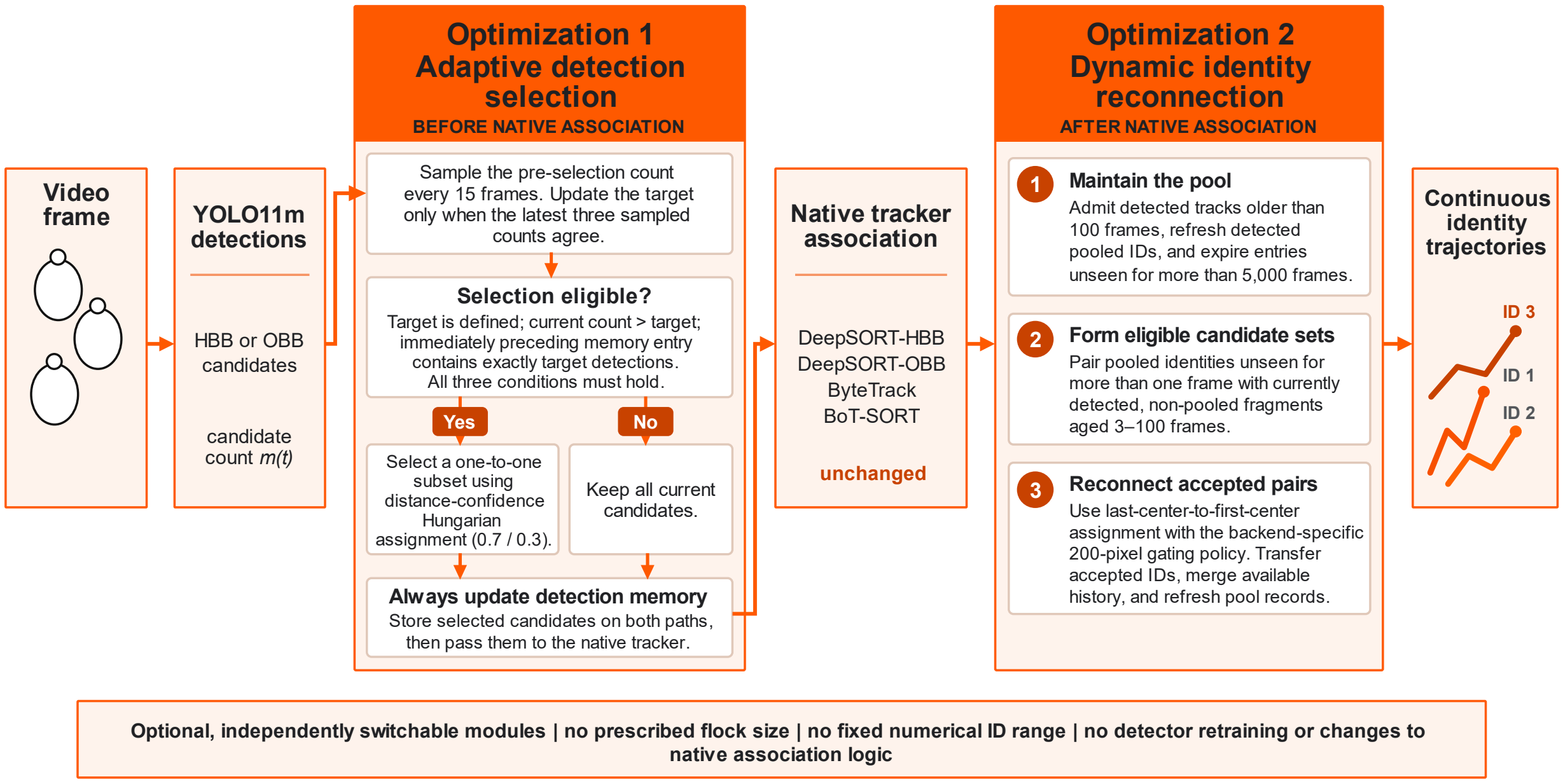

**Figure 2. Prevention–repair architecture. ADS removes surplus detector candidates before native association; DIR reconnects eligible fragments afterward using an expiring identity pool. The modules are independently switchable and require no prescribed flock size or reserved ID range. The insertion points and eligibility rules are shared across the four trackers; Section 3.6.2 describes backend-specific assignment behavior.**

## 3.5 Adaptive detection selection (ADS)

ADS makes two decisions. It estimates a target from repeated counts of detector outputs. When the current count exceeds that target, ADS can use the locations retained in the preceding frame to select which candidates to keep. The estimated count can differ from the number of birds present.

In all four pipelines, we defined the detection region in pixel coordinates as

$$\mathcal{R} = \{(x, y): x_{\min} \le x \le x_{\max},\ y_{\min} \le y \le y_{\max}\} \tag{3}$$

and set pixels outside this region to zero before inference, giving the input image

$$I'_t(x, y) = \begin{cases} I_t(x, y), & (x, y) \in \mathcal{R}, \\ 0, & (x, y) \notin \mathcal{R}. \end{cases} \tag{4}$$

The six primary recordings used $x$ = 270–1900 and $y$ = 100–1600, including the boundaries. The region diagonal normalizes the distances in ADS. ByteTrack and BoT-SORT apply ADS before native association.

### *3.5.1 Estimating the count target*

Let $m_t$ be the number of current detector candidates after inference and class filtering but before count-constrained selection. Detection and the surplus check run on each processed frame. Target estimation samples $m_t$ every $H = 15$ frames and retains a rolling window of the latest $L = 3$ sampled counts. It does not average all counts within a 15-frame block. If $r_k = m_{kH}$ is the $k$th sampled count, the count target $\widehat{N}_k$ is updated as

$$\widehat{N}_k = \begin{cases} r_k, & r_{k-L+1} = r_{k-L+2} = \cdots = r_k, \\ \widehat{N}_{k-1}, & \text{otherwise.} \end{cases} \tag{5}$$

Before the first stable window, $\widehat{N}_k$ is undefined and no count-constrained selection is performed. Once initialized, the preceding target remains active until a different count appears in three consecutive sampled observations. The target can therefore increase or decrease during a sequence. With the present settings, initial establishment or a change requires agreement over three samples spanning 30 frames between the first and third observations; the first possible initialization occurs at frame 45.

Equation (5) updates the target only when the three latest samples agree. We used half-second checks to require agreement over one second at 30 frames per second. This choice discounts isolated fluctuations at the cost of delayed response. The values were set during development, and we have no preregistration record. Development records show that the OBB sampling interval changed from 30 to 15 frames. We cannot rule out that results on the evaluation videos informed this change. We therefore treat these values as engineering settings and make no claim of optimality.

At startup, all detections pass through for at least 45 frames, or 1.5 s at 30 frames per second. At initialization the sampled count equals the target, so filtering can first occur at frame 46. A sustained step in the observed count takes 30–44 frames to confirm, depending on its phase. Inconsistent samples can extend that delay. A duplicate can already start a track before initialization. During an increase an outdated low target can suppress a genuine newcomer. During a decrease ADS cannot fill the deficit.

At frame $t$, let $\widehat{N}_t$ be the most recently established target. Selection is activated only when

$$m_t > \widehat{N}_t \tag{6}$$

and the immediately preceding frame contains exactly $\widehat{N}_t$ retained detections. Otherwise, all current candidates pass through. ADS stores the retained boxes after every frame. The buffer holds up to five sets, but only the latest supplies positions for the next assignment.

### *3.5.2 Distance-confidence assignment*

Let the remembered and current detection centers be

$$P_i = (x_i, y_i), \quad i = 1, \ldots, \widehat{N}_t, \tag{7}$$

$$Q_j = (u_j, v_j), \quad j = 1, \ldots, m_t, \tag{8}$$

and let $s_j \in [0,1]$ be the confidence of current candidate $j$. The Euclidean displacement is

$$d_{ij} = \left\| P_i - Q_j \right\|_2. \tag{9}$$

Distance is normalized by the diagonal of the configured region:

$$D_{\max} = \sqrt{(x_{\max} - x_{\min})^2 + (y_{\max} - y_{\min})^2}, \tag{10}$$

$$\bar{d}_{ij} = \frac{d_{ij}}{D_{\max}}. \tag{11}$$

The pairwise cost is

$$C_{ij}^{\text{det}} = \alpha_d \bar{d}_{ij} - \alpha_s s_j, \tag{12}$$

with $\alpha_d = 0.7$ and $\alpha_s = 0.3$. Shorter displacement and higher confidence reduce the assignment cost.

Define $z_{ij} \in \{0,1\}$, where $z_{ij} = 1$ when remembered detection $i$ is assigned to current candidate $j$. The model is

$$\min_{\boldsymbol{z}} \sum_{i=1}^{\widehat{N}_t} \sum_{j=1}^{m_t} C_{ij}^{\text{det}} z_{ij} \tag{13}$$

subject to

$$\sum_{j=1}^{m_t} z_{ij} = 1, \quad i = 1, \ldots, \widehat{N}_t, \tag{14}$$

$$\sum_{i=1}^{\widehat{N}_t} z_{ij} \leq 1, \quad j = 1, \ldots, m_t. \tag{15}$$

The rectangular linear assignment produces exactly $\widehat{N}_t$ mutually exclusive selections. Assigned candidates are retained and unassigned surplus candidates are removed. Each remembered location must select one distinct current candidate, so the decision uses the spatial arrangement of the previous detections rather than confidence ranking alone. ADS changes only candidate membership; the selected boxes and scores are passed onward without geometric modification. No identity is assigned at this stage.

**Algorithm 1. Adaptive detection selection (ADS)**

1. Obtain the pre-selection detector candidates.
2. Every 15 frames, record their count and retain the three latest samples.
3. If all three samples are identical, initialize or update $\widehat{N}_t$; otherwise retain the preceding target.
4. If the target is undefined, the current candidate count does not exceed the target, or the immediately preceding memory entry does not contain exactly the target number of detections, retain all current candidates and proceed to Step 7.
5. Compute remembered-to-current normalized distances and the distance-confidence cost matrix.
6. Solve the one-to-one assignment and retain the $\widehat{N}_t$ assigned candidates.
7. Store the retained detections in memory on both the selection and bypass paths. Pass consistently indexed boxes, scores, classes, and available feature rows to the native tracker.

ADS has a surplus-only intervention rule: its output is a subset of the current detections, and frames at or below the target remain unchanged. The target is not a permanent upper bound on the tracker’s output because selection is bypassed when the previous-frame reference is incompatible. Removed candidates are not necessarily false positives; a stable detector error can also become the target, as discussed in Section 5.2.

## 3.6 Dynamic identity reconnection (DIR): persistence-guided fragment repair

DIR is a post-association binary assignment between inactive pooled identities and eligible young tracks. It separates an identity’s retention from the native track object’s active lifecycle: a mature identity can remain eligible for reconnection after native association has stopped maintaining it as an active trajectory. Eligibility depends on track persistence, not on whether the ID belongs to the first $N$ assigned numbers. The pool has an expiration rule but no prescribed maximum size. Here, “stable” means eligible under the longevity rule, not independently verified as a correct biological identity.

### *3.6.1 Dynamic pool maintenance*

Let $\mathcal{I}_t$ be the reconnection-ID pool at frame $t$. Let $a_i(t)$ be the backend-specific track age, let $\delta_i(t) = 1$ indicate that track $i$ is associated with a detection in the current frame, and let $\ell_i$ be the most recent detected frame stored for a pooled ID.

A detected track is admitted when

$$a_i(t) > A, \quad A = 100. \tag{16}$$

Thus,

$$a_i(t) > 100 \text{ and } \delta_i(t) = 1 \Rightarrow i \in \mathcal{I}_t. \tag{17}$$

Whenever a pooled ID is detected, its current track reference and last-seen frame are refreshed. An ID is removed only after it has not been detected for more than

$$E = 5000 \tag{18}$$

frames:

$$t - \ell_i > E \Rightarrow i \notin \mathcal{I}_t. \tag{19}$$

The pool retains an entry for up to 5,000 unseen updates, about 167 s at 30 frames per second. We chose a minimum age of more than 100 updates, about 3.3 s, to limit admission of short-lived duplicates. Age measures elapsed track life and can include missed observations. A young track can fragment before it qualifies. A persistent duplicate can still enter.

A native buffer and the pool measure different intervals. DeepSORT allows up to 30 missed updates and ByteTrack and BoT-SORT use a 300-update buffer. A native track can remain recoverable for the tracker even if it was too young to enter the pool. Conversely, a pooled identity can become eligible for transfer while the native tracker still retains the lost track. DIR does not wait for that buffer to expire.

### *3.6.2 Reconnection assignment*

The inactive pooled candidate set is

$$\mathcal{D}_t = \{i \in \mathcal{I}_t : t - \ell_i > 1\}. \tag{20}$$

A difference of one update is insufficient. A transfer can first occur two updates after the last stored observation, provided an eligible fragment already exists. This interval measures time since the pooled observation. It need not equal the duration of an occlusion.

Let $\mathcal{O}_t$ contain currently detected young tracks whose IDs are not already pooled:

$$\mathcal{O}_t = \{j : \mathrm{ID}_j \notin \mathcal{I}_t,\ 3 \leq a_j(t) \leq 100,\ \delta_j(t) = 1\}. \tag{21}$$

No comparison between the numerical track ID and a fixed limit is used. For inactive pooled identity $i$, let its last recorded center be $p_i = (x_i^d, y_i^d)$. For young track $j$, let its first recorded center be $q_j = (x_j^n, y_j^n)$. The cost is

$$C_{ij}^{\mathrm{trk}} = \left\| p_i - q_j \right\|_2. \tag{22}$$

Using the young trajectory’s first center compares the segments near their break rather than at the young track’s later position. The endpoint-to-endpoint cost assumes that a fragment beginning near an interrupted trajectory may belong to the same bird. It provides no appearance-based identification and cannot guarantee identity during long or crowded occlusions.

Define $x_{ij} \in \{0,1\}$, where $x_{ij} = 1$ if inactive pooled identity $i$ is assigned to young track $j$. The DeepSORT implementations obtain a rectangular candidate assignment by minimizing

$$\min_{\boldsymbol{x}} \sum_{i \in \mathcal{D}_t} \sum_{j \in \mathcal{O}_t} C_{ij}^{\mathrm{trk}} x_{ij} \tag{23}$$

subject to

$$\sum_{j \in \mathcal{O}_t} x_{ij} \leq 1, \quad i \in \mathcal{D}_t, \tag{24}$$

$$\sum_{i \in \mathcal{D}_t} x_{ij} \leq 1, \quad j \in \mathcal{O}_t. \tag{25}$$

Let

$$K_t = \min(|\mathcal{D}_t|, |\mathcal{O}_t|). \tag{26}$$

The rectangular Hungarian candidate solution contains $K_t$ mutually exclusive pairs:

$$\sum_{i \in \mathcal{D}_t} \sum_{j \in \mathcal{O}_t} x_{ij} = K_t. \tag{27}$$

An assigned pair is accepted only when

$$C_{ij}^{\mathrm{trk}} < \tau, \quad \tau = 200 \text{ pixels}. \tag{28}$$

In DeepSORT-HBB and DeepSORT-OBB, the distance gate is applied after the minimum-cost candidate assignment. Rejected pairs are not rematched in that step, so this procedure does not necessarily maximize the number of feasible gated reconnections. ByteTrack and BoT-SORT instead pass the same nominal 200-pixel threshold to the native assignment helper. Its default LAPJV path incorporates a cost limit during assignment, whereas its SciPy fallback solves and then filters pairs. These backends share the pool, candidate-eligibility, and endpoint-distance design, but their thresholded assignment results need not be identical. The solver differences concern implementation; the underlying biological assumption is the same.

For an accepted pair, the young track inherits the pooled ID. Available position history and continuity metadata are merged, the obsolete track object is removed or marked as removed, and the pool entry is redirected to the current track. Pairs outside the distance gate remain separate native tracks. One-to-one matching prevents an inactive identity or a young fragment from participating in multiple accepted transfers within the same step. DIR reconnects identity records; it does not generate detections for the unobserved interval.

**Algorithm 2. Dynamic identity reconnection (DIR)**

1. After native association, add every currently detected track older than 100 frames to the dynamic pool.
2. Refresh the track reference and last-seen frame for every detected pooled identity.
3. Remove pool entries unseen for more than 5,000 frames.
4. Construct $\mathcal{D}_t$ from pooled identities absent for more than one frame and $\mathcal{O}_t$ from detected non-pooled tracks aged 3–100 frames.
5. Compute all last-center-to-first-center distances.
6. Solve one-to-one assignment using the backend’s 200-pixel gating policy described above.
7. Transfer the pooled ID, merge available history and continuity metadata, retire the obsolete track object, and refresh the pool entry.

DeepSORT-HBB, DeepSORT-OBB, ByteTrack, and BoT-SORT share the admission, expiration, age-window, and endpoint-distance policies. Reusing this module design requires backend-specific handling of the thresholded solver, track-age definition, lifecycle lists, and history storage; it does not imply bit-for-bit identical outputs.

In the archived DeepSORT implementation a transfer can export the previous box at the transfer step. We retained the original outputs and evaluated sensitivity to this behavior in the additional recordings (Section 4.7).

## 3.7 ReID and experimental configurations

OSNet-x0.75 ReID [29] was retained as a separate DeepSORT comparator. The fold-specific ReID splits were designed to exclude the evaluation group. Within the five development videos, however, the training and validation manifests shared 899–900 source-image paths per split. We used validation loss to select the ReID checkpoint and treat this comparison as descriptive. HBB DeepSORT used axis-aligned crops. OBB crops were perspective-warped, rotated to a common orientation, padded, and resized to $256 \times 128$ pixels. Training used 30 epochs, Adam, initial learning rate $3 \times 10^{-4}$, weight decay $5 \times 10^{-4}$, cosine scheduling, batch size 32, and equally weighted cross-entropy and batch-hard triplet losses.

We tested each of four pipelines without ReID at baseline, with ADS alone, with DIR alone and with both modules. DeepSORT-HBB and DeepSORT-OBB each had one further configuration with ReID alone (Table 2).

**Table 2. Experimental configuration matrix.**

| Backbone | Baseline | ReID only | ADS only | DIR only | Both modules |
| --- | --- | --- | --- | --- | --- |
| DeepSORT-HBB | ✓ | ✓ | ✓ | ✓ | ✓ |
| DeepSORT-OBB | ✓ | ✓ | ✓ | ✓ | ✓ |
| ByteTrack-HBB | ✓ | — | ✓ | ✓ | ✓ |
| BoT-SORT-HBB | ✓ | — | ✓ | ✓ | ✓ |

We compared the 18 configurations within recordings, holding detector geometry and tracker fixed for each module comparison. The DeepSORT-HBB comparison with ADS alone also includes the track deletion difference in Section 3.4. Comparisons across pipelines provide context.

## 3.8 Scoring, frame alignment and paired comparisons

Each run processed 20,001 frames. We scored 61 images spanning nominal frames 30 to 18,030, using the alignment below. At each time we matched output and reference centers one to one by Hungarian assignment with a 50-pixel threshold. We retained 15 reference entries per image (915 per recording), including eight entries marked invisible in V4. We counted an identity switch (IDS) when the track number matched to a reference individual changed from its previous match [24, 25].

We accumulated the matched counts for each pair of reference and predicted identities and assigned identities one to one over each video. IDTP counts observations credited to this assignment. The remaining predictions and references contribute IDFP and IDFN, respectively. The identity F1 score is

$$\mathrm{IDF1} = \frac{2\mathrm{IDTP}}{2\mathrm{IDTP} + \mathrm{IDFP} + \mathrm{IDFN}} \tag{29}$$

For GT reference entries, FP unmatched predictions and FN unmatched references, multiple-object tracking accuracy is

$$\mathrm{MOTA} = 1 - \frac{\mathrm{FN} + \mathrm{FP} + \mathrm{IDS}}{\mathrm{GT}} \tag{30}$$

We located the annotated images in the source videos by exact pixel agreement within the analysis region. All 366 occurred 2–33 frames later than their nominal frame numbers. The offset varied over time. We therefore read the archived prediction at the step corresponding to each matched image. In 324 six-frame windows across the 108 runs, the overlaid labels agreed most closely with that step. The exported tracks covered all scored frames, ending at step 19,980 for DeepSORT and 20,001 for ByteTrack and BoT-SORT (Timing). This check supports the mapping but cannot replace a complete acquisition log. The supplement gives both sets of scores and the mapping (Folds_aligned, Folds_nominal and Frame_map).

We calculated each difference within video and pipeline, then weighted the six videos equally. We report means, sample standard deviations, ranges and individual contrasts. Shared training videos and acquisition conditions limit inference, so these statistics describe the observed groups. We also recalculated the mean difference after leaving out each video in turn. No model was refitted for this check.

The historical logs contain a single retained wall-clock measurement for each configuration and fold. The Timing sheet records these observations for reproducibility. Run order, warm-up and component timing were uncontrolled. We draw no comparative speed conclusions.

## 3.9 Additional recordings and intervention checks

We used the first 180 s from each of eight overhead recordings from the University of Campinas, Brazil (UNICAMP, U01–U08) [32, 33]. Seven groups of ten broilers were represented. U04 and U08 recorded the same group on different days. We standardized the clips to $1280 \times 720$ pixels and sampled the first new frame in each second. U02 contained no new frame in second 71. We retained the gap, giving 1,439 images with 14,244 visible boxes.

We used the released boxes and scores to prepare candidate labels. We assigned IDs by optical flow and one-to-one matching independently of the released track numbers, then reviewed the labels manually. We also examined a 60-s high-activity clip of 15 birds (H01) and an 80-s clip from later in U06 containing a prolonged occlusion behind a drinker (F01). For H01 we sampled the frame on display at each whole second. We initialized candidate IDs from an earlier BoT-SORT run with both modules and a different detector checkpoint (epoch 73). Bidirectional optical flow and seven earlier tracking configurations guided propagation. We manually checked the 60 H01 and 80 F01 reference images. We had no independent identity markers during complete occlusion.

For all ten clips we used a separate YOLO11m-HBB detector. Training included 288 images from the six primary recordings and 768 from the eight UNICAMP recordings. Validation used 72 and 96 images, respectively. UNICAMP training labels included reviewed candidate boxes from Qwen4. We selected epoch 95 of 100 by validation performance. The eight 3-min windows were separate in time from detector training, although the recordings were shared. Four training images fell within F01. H01 used a pen mask spanning $x = 520–1999$ and $y = 100–1539$ pixels. U01–U08 and F01 used the full frame.

We ran the three HBB trackers without ReID at baseline, with ADS, with DIR and with both modules. The 120 runs used the same candidates per clip (image size 1280, thresholds in Section 3.3). A fresh detector pass over all 47,269 frames (Ultralytics 8.4.56, PyTorch 2.7.1, NVIDIA GeForce RTX 5090) reproduced all 478,361 cached candidates in order. At each reference time we maximized the number of one-to-one matches at IoU $\geq 0.50$ and then their total IoU. This criterion accommodated different image scales. We report these comparisons separately from the primary center-distance analysis.

We rescored fixed tracks at 1, 2, 5 and 10 s, recomputing identity assignments and switches for each integer-second starting offset. We averaged offsets within each clip and tracker before averaging across clips and trackers. We also subsampled the primary annotations at 20 and 30 s. The Per_second sheet reports 18,948 records at 1 Hz across the 120 runs, including box counts before and after selection, tracker outputs and observed switches. ID_switches gives the previous and current matches for all 1,080 switches across runs. We counted each switch at the later match, even across missed observations. Separate columns summarize detection counts, ADS removals and DIR transfers over all frames with timestamps in each one-second interval.

We reconstructed ADS selections from the boxes and the ByteTrack assignment rule, checked the retained counts against all three trackers and verified selected indices with two solvers. We matched boxes to references before and after filtering. We logged DIR admissions and transfers, measuring each gap from the last pooled observation. For the combined runs in U01–U08, we examined 16 windows (2,296 frames). We sought the nearest annotated endpoints within 30 frames before the last output and after each transfer. We classified repeated transfers of the same ID within one interval separately. For tracks never output together, we used bidirectional optical flow between references and required at least three supporting frames on each side of the transfer.

# 4. Results

## 4.1 Identity consistency across four tracking pipelines

With both modules, mean IDF1 increased and mean switch counts decreased in all four pipelines (Table 3). Across the 24 pipeline–video pairs, mean IDF1 rose from 0.6728 to 0.8802 and mean IDS fell from 42.42 to 10.96. Across all pairs, the total number of observed switches fell from 1,018 to 263 (74%). MOTA increased from 0.9367 to 0.9716. The largest IDF1 increase occurred in DeepSORT-HBB, which had the lowest baseline mean.

Frame alignment affected absolute scores. For example, using the nominal frame numbers gave 220 false positives and 248 false negatives for baseline ByteTrack across six videos. Matching the images reduced these counts to 16 and 47, respectively, and changed mean MOTA from 0.8856 to 0.9607. With the aligned frames, adding both modules reduced false positives from 16 to 7 but increased misses from 47 to 58. The reduction in switches from 153 to 62 accounted for most of the MOTA gain.

**Table 3. Scores at image-aligned reference times. Entries are means ± sample SD across six videos. IDS counts observed identity switches per video.**

| Pipeline | Configuration | IDF1 | MOTA | IDS |
|---|---|---:|---:|---:|
| DeepSORT-HBB | Baseline | 0.5696 ± 0.0922 | 0.9228 ± 0.0502 | 60.00 ± 36.89 |
| | ReID | 0.6722 ± 0.0862 | 0.9475 ± 0.0313 | 37.33 ± 19.81 |
| | ADS | 0.7213 ± 0.1052 | 0.9528 ± 0.0407 | 32.50 ± 26.43 |
| | DIR | 0.8427 ± 0.0618 | 0.9721 ± 0.0219 | 14.50 ± 10.65 |
| | **ADS + DIR** | **0.8639 ± 0.0794** | **0.9747 ± 0.0230** | **12.50 ± 10.07** |
| DeepSORT-OBB | Baseline | 0.6044 ± 0.0984 | 0.9018 ± 0.0591 | 59.67 ± 26.35 |
| | ReID | 0.6363 ± 0.0784 | 0.9182 ± 0.0481 | 44.67 ± 17.82 |
| | ADS | 0.7102 ± 0.0927 | 0.9317 ± 0.0613 | 34.83 ± 20.67 |
| | DIR | 0.8753 ± 0.0987 | 0.9539 ± 0.0430 | 12.00 ± 9.12 |
| | **ADS + DIR** | **0.8757 ± 0.1014** | **0.9576 ± 0.0477** | **11.17 ± 8.93** |
| ByteTrack | Baseline | 0.7489 ± 0.0978 | 0.9607 ± 0.0280 | 25.50 ± 16.71 |
| | ADS | 0.8390 ± 0.0994 | 0.9727 ± 0.0272 | 14.33 ± 13.75 |
| | DIR | 0.8108 ± 0.1073 | 0.9694 ± 0.0230 | 17.50 ± 12.49 |
| | **ADS + DIR** | **0.8877 ± 0.0536** | **0.9769 ± 0.0201** | **10.33 ± 7.28** |
| BoT-SORT | Baseline | 0.7685 ± 0.1128 | 0.9617 ± 0.0270 | 24.50 ± 16.21 |
| | ADS | 0.8444 ± 0.1196 | 0.9723 ± 0.0276 | 14.67 ± 14.25 |
| | DIR | 0.8429 ± 0.0934 | 0.9710 ± 0.0224 | 15.83 ± 11.62 |
| | **ADS + DIR** | **0.8935 ± 0.0699** | **0.9774 ± 0.0214** | **9.83 ± 8.47** |

## 4.2 Effects of each module

ADS alone increased mean IDF1 by 7.59–15.17 percentage points. DIR alone increased it by 6.19–27.31 points (Table 4). For both DeepSORT geometries the increase with DIR was larger than with ADS. The order reversed for ByteTrack. For BoT-SORT the two increases differed by only 0.15 points.

Using both modules increased mean IDF1 by 12.50–29.43 points, increased MOTA by 1.57–5.57 points and reduced mean IDS by 14.67–48.50 per video. The additional IDF1 gain over DIR alone was small for DeepSORT-OBB, from 0.8753 to 0.8757. Combining the modules therefore added little to this pipeline’s mean identity score.

Table A1 separates detection errors from identity errors. DIR alone changed the pooled false positives and misses by at most one in each pipeline, while the combined IDFP and IDFN counts fell by 24.7–68.5%. Its IDF1 gains therefore came from identity assignment and not from detection. ADS alone removed 9–23 false positives per pipeline and added 8–10 misses.

**Table 4. Mean paired differences from baseline. IDF1 and MOTA differences are in percentage points. Ranges span the six observed video differences. Negative ΔIDS means fewer switches.**

| Pipeline | Modules | ΔIDF1 | Range of ΔIDF1 | ΔMOTA | ΔIDS |
| --- | --- | ---: | ---: | ---: | ---: |
| DeepSORT-HBB | ADS | +15.17 | +10.95 to +20.85 | +3.01 | −27.50 |
| | DIR | +27.31 | +20.10 to +33.77 | +4.94 | −45.50 |
| | **ADS + DIR** | **+29.43** | **+20.15 to +33.17** | **+5.19** | **−47.50** |
| DeepSORT-OBB | ADS | +10.58 | +6.60 to +23.91 | +2.99 | −24.83 |
| | DIR | +27.09 | +19.36 to +37.69 | +5.21 | −47.67 |
| | **ADS + DIR** | **+27.13** | **+20.08 to +41.05** | **+5.57** | **−48.50** |
| ByteTrack | ADS | +9.01 | +5.04 to +13.25 | +1.20 | −11.17 |
| | DIR | +6.19 | −1.53 to +9.72 | +0.87 | −8.00 |
| | **ADS + DIR** | **+13.88** | **+8.10 to +25.07** | **+1.62** | **−15.17** |
| BoT-SORT | ADS | +7.59 | +2.30 to +17.08 | +1.06 | −9.83 |
| | DIR | +7.44 | +1.75 to +14.60 | +0.93 | −8.67 |
| | **ADS + DIR** | **+12.50** | **+5.04 to +21.55** | **+1.57** | **−14.67** |

## 4.3 Variation across videos and sampling intervals

IDF1 increased in all 24 comparisons of both modules with baseline (Table 5). Increases ranged from 5.04 points for BoT-SORT on V2 to 41.05 points for DeepSORT-OBB on V1. Omitting each video in turn gave mean increases of 19.54–21.93 points across the remaining five videos and four pipelines.

The combined gain averaged 20.735 points with 10-s annotations, 20.727 with 20-s annotations and 20.687 with 30-s annotations. Mean observed switches with both modules declined from 10.96 to 9.42 over this range. With the original nominal frame numbers the 10-s gain averaged 19.758 points and all 24 paired differences were still positive.

**Table 5. IDF1 gain in percentage points for ADS + DIR versus baseline by video.**

| Pipeline | V1 | V2 | V3 | V4 | V5 | V6 | Mean |
| --- | ---: | ---: | ---: | ---: | ---: | ---: | ---: |
| DeepSORT-HBB | +32.11 | +33.17 | +20.15 | +32.45 | +29.49 | +29.24 | +29.43 |
| DeepSORT-OBB | +41.05 | +29.36 | +20.08 | +21.35 | +28.47 | +22.49 | +27.13 |
| ByteTrack | +13.92 | +8.10 | +9.77 | +16.67 | +9.71 | +25.07 | +13.88 |
| BoT-SORT | +19.81 | +5.04 | +9.12 | +21.55 | +8.07 | +11.40 | +12.50 |

## 4.4 Geometry and appearance information

The baseline IDF1 of DeepSORT was higher with oriented boxes than with horizontal boxes (0.6044 versus 0.5696). The difference narrowed when both modules were active (0.8757 versus 0.8639). These pipelines used different detectors, so the contrast does not isolate orientation.

Adding ReID alone raised the mean IDF1 of DeepSORT-HBB to 0.6722 and DeepSORT-OBB to 0.6363. Both gains were smaller than those with DIR alone. Internal overlap in the ReID development data limits interpretation of the comparison.

## 4.5 Chicken cases illustrate the prevention and repair pathways

The wing-induced surplus and non-maximum-suppression (NMS) examples illustrate the candidate-selection problem addressed by ADS (Figures 5 and 8). Crowding, detection gaps, prolonged occlusion, and changes in OBB geometry illustrate interrupted identities that DIR is designed to reconnect (Figures 3, 4, 6, 7, and 9). Unless a caption explicitly describes the same event, baseline and optimized rows are separate examples rather than two runs of one frame-matched sequence. The panels explain the intervention logic; the paired quantitative comparisons provide the evidence for its aggregate effect.

In Figure 1A1, the bird tracked as ID 83 approaches birds tracked as IDs 50 and 102. Overlap in the cluster makes association ambiguous (A2), and the baseline replaces IDs 50 and 102 with new IDs 114 and 112 after separation (A3). Figure 3 repeats this baseline event in the upper row. In the separate optimized example below it, the tracker retains the existing track IDs as the bird tracked as ID 6 enters a dense group.

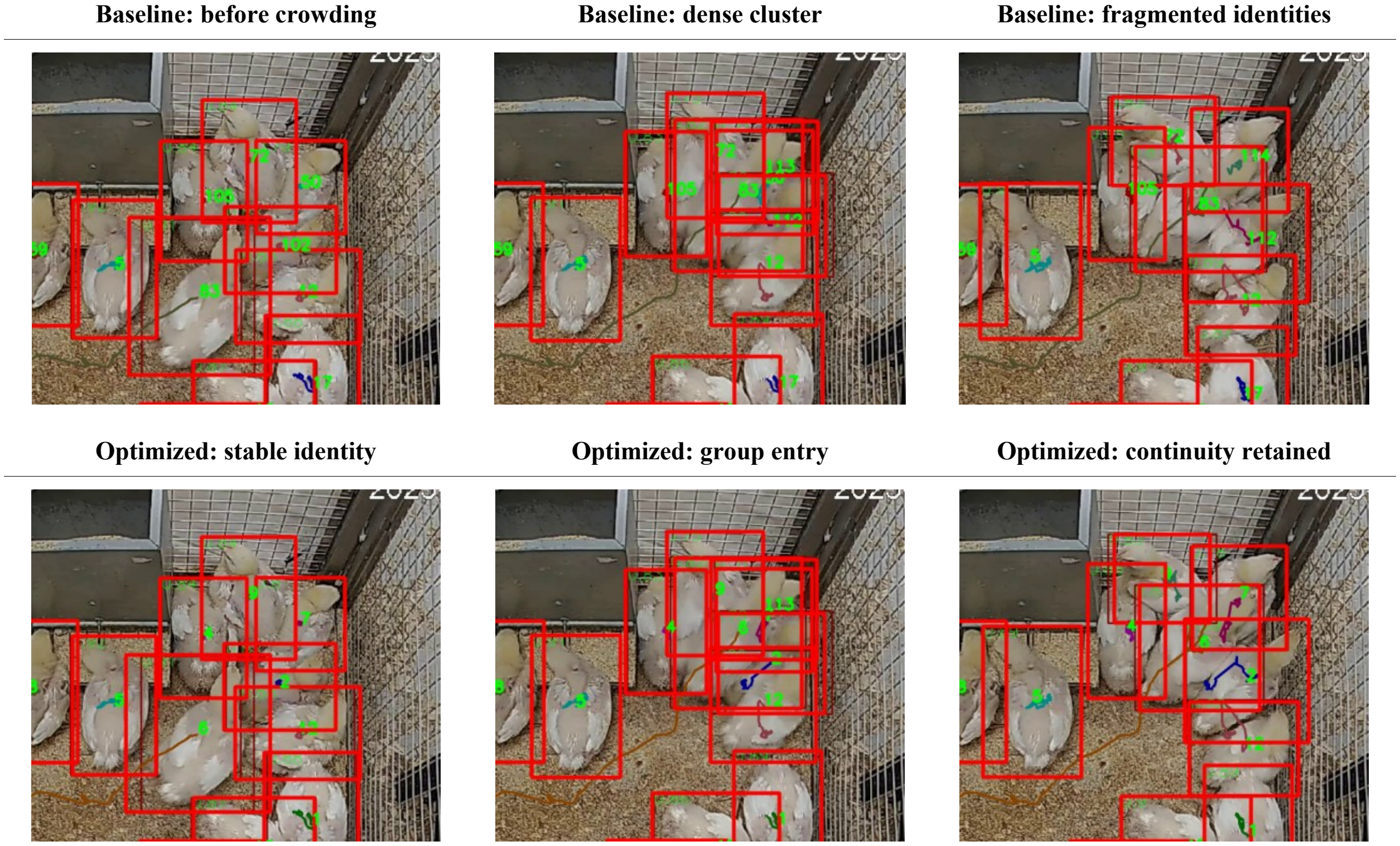

**Figure 3. Crowding-related identity fragmentation (upper row) and track ID continuity with DIR (lower row). The rows show separate examples, each progressing from left to right.**

In Figure 1B, the bird tracked as ID 230 enters a tightly packed group (B1), is missed during overlap and occlusion (B2), and receives ID 280 on reappearance (B3). Figure 4 contrasts this baseline failure with a separate optimized example in which DIR assigns the earlier track ID 10 to a new fragment after a detection gap.

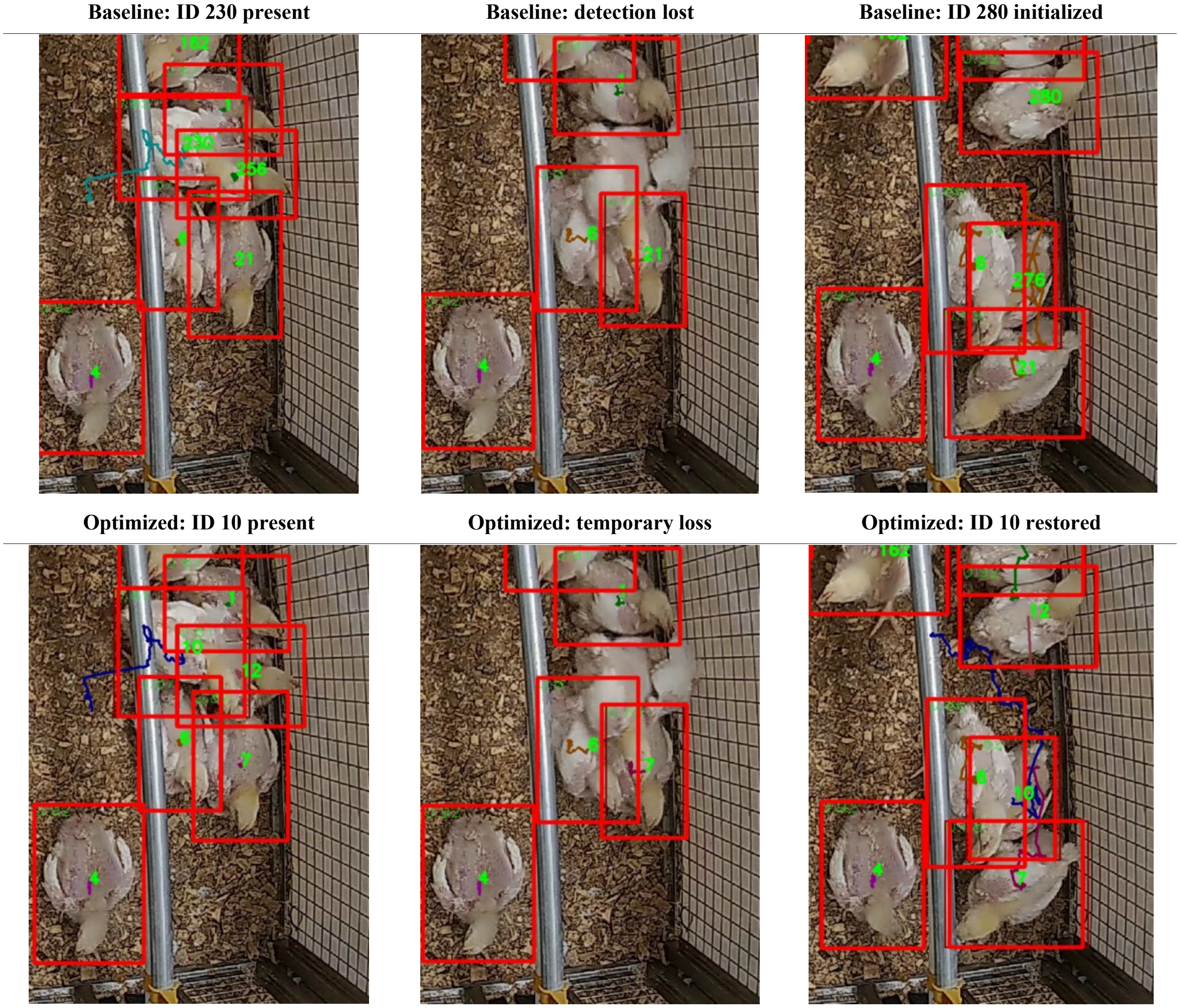

**Figure 4. Detection loss during crowding (upper row) and reconnection with DIR (lower row). The rows show separate examples, each progressing from left to right.**

In Figure 1C, the bird is initially tracked as ID 6 (C1). An extended wing is then retained as a separate detection (C2), disrupting the trajectory and producing a new track, ID 80 (C3). The lower row of Figure 5 illustrates how ADS rejects a surplus candidate while retaining ID 6.

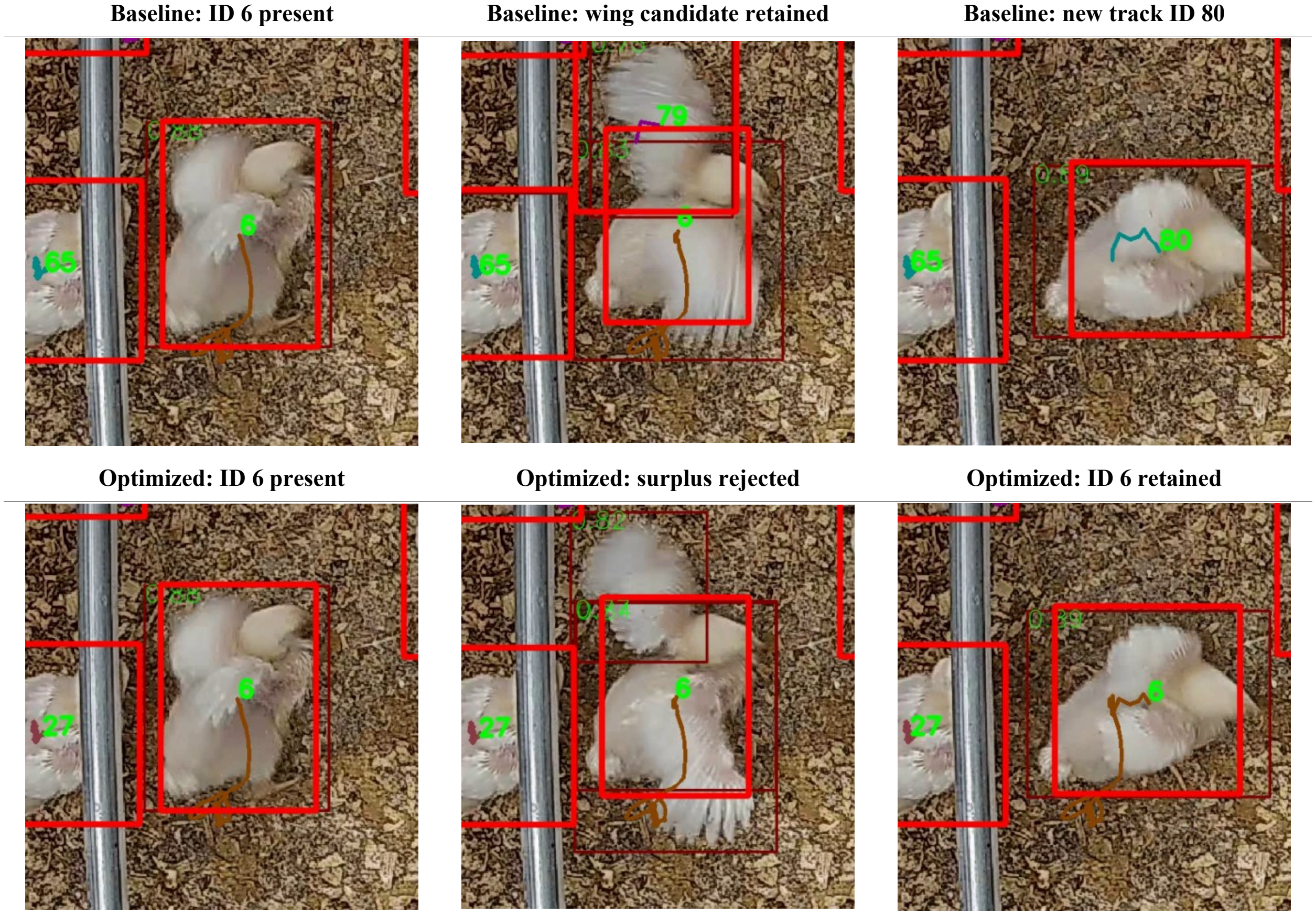

**Figure 5. Wing-induced surplus detection (upper row) and candidate selection with ADS (lower row). Each sequence progresses from left to right.**

In Figure 1D, an atypical pose and partial obstruction interrupt the detection of a bird tracked as ID 83 (D1–D2). The baseline initializes ID 98 when it is detected again (D3). In the separate optimized example in Figure 6, DIR reuses track ID 13 after a short interruption.

| Baseline: ID 83 present | Baseline: short gap | Baseline: ID 98 initialized |
| --- | --- | --- |
| 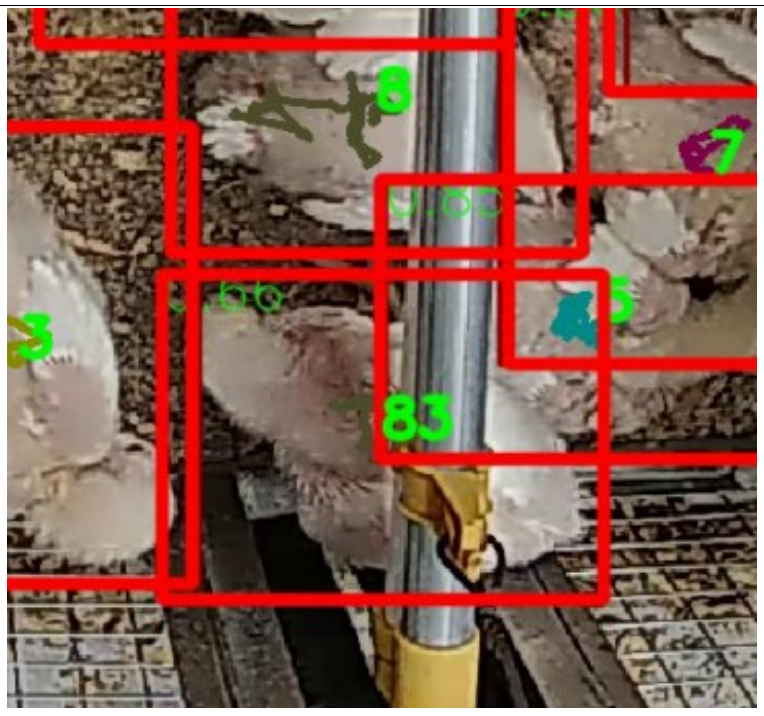 | 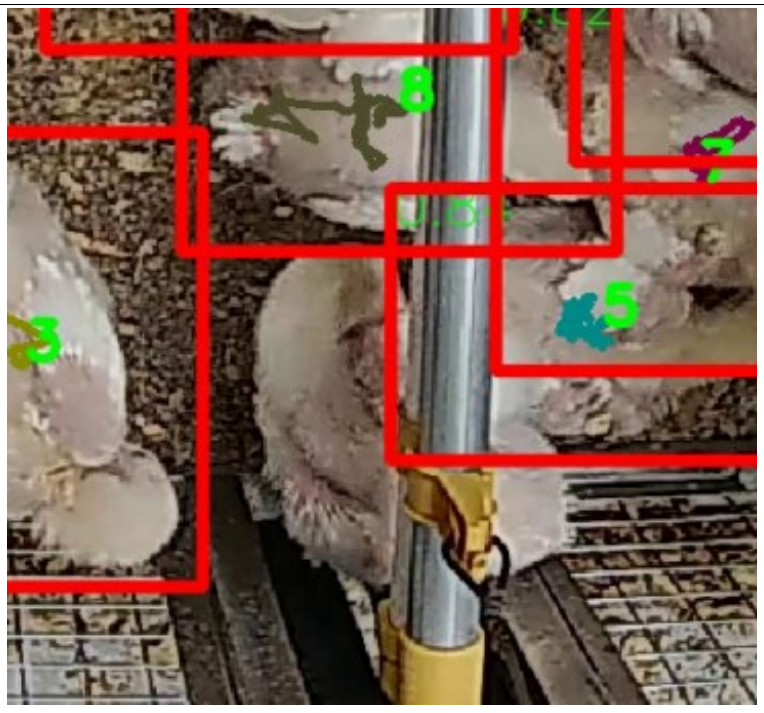 | 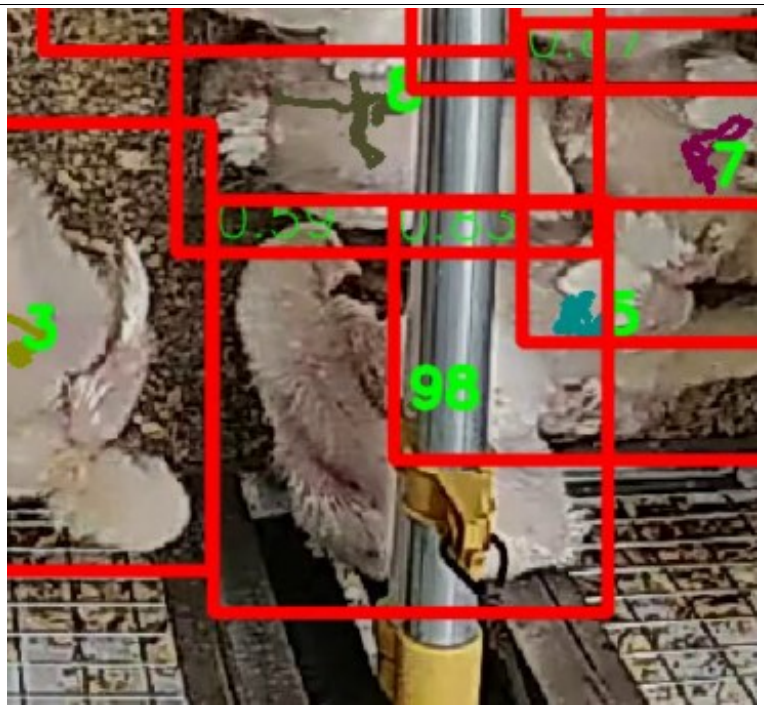 |
| **Optimized: ID 13 present** | **Optimized: short gap** | **Optimized: ID 13 restored** |
| 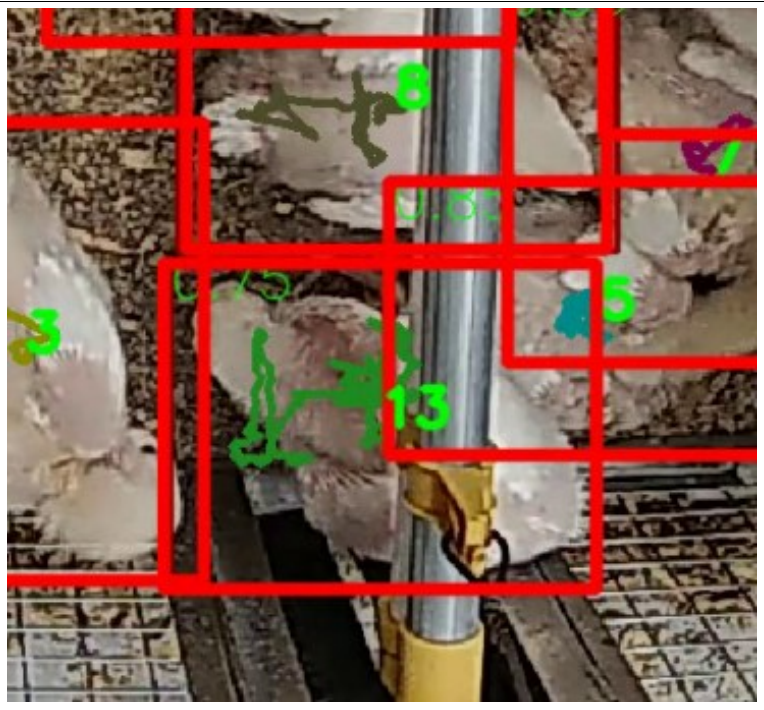 | 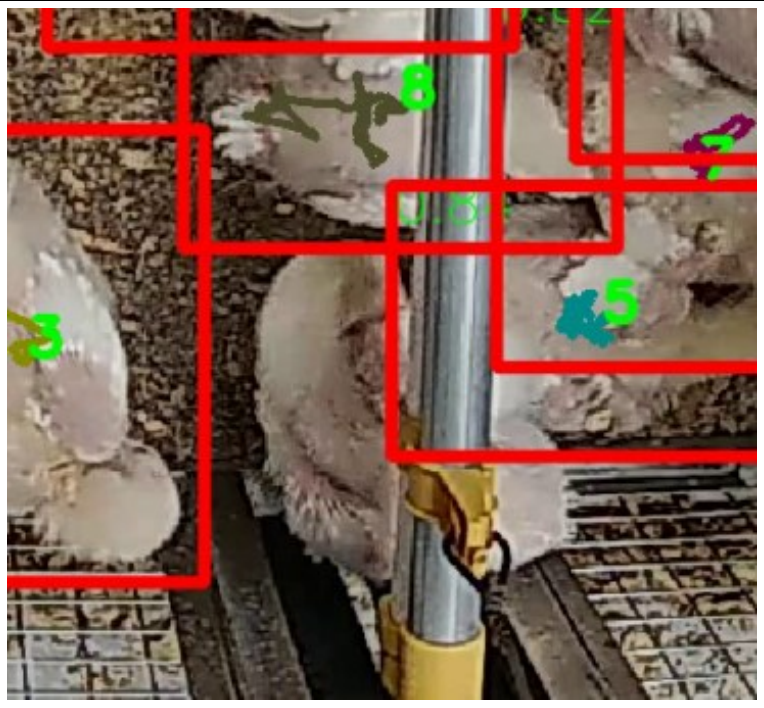 | 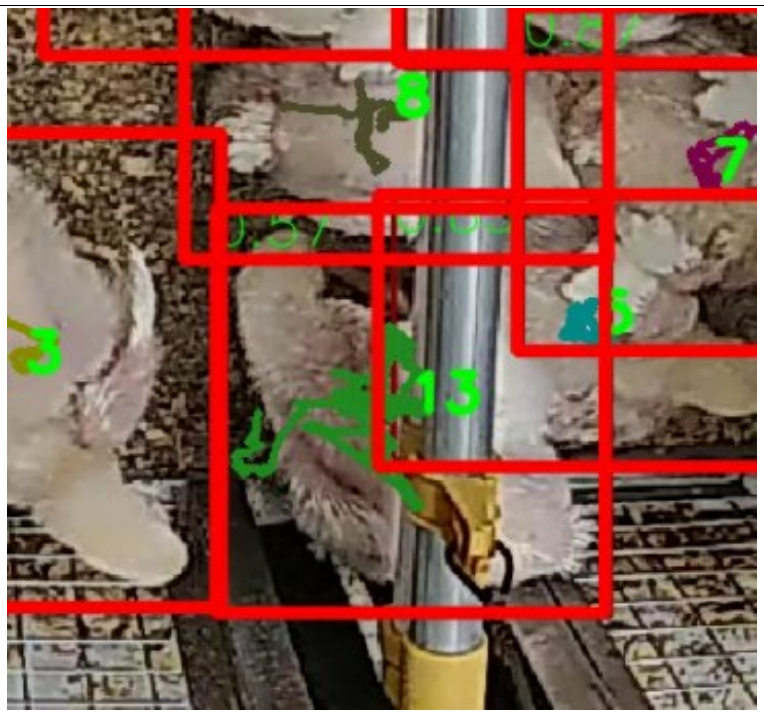 |

**Figure 6. Fragmentation after a short detection gap (upper row) and reconnection with DIR (lower row). The rows show separate examples, each progressing from left to right.**

In Figure 1E, neighboring birds occlude the bird tracked as ID 367 for approximately two minutes (E1–E2). The baseline assigns ID 370 when it reappears (E3). The separate optimized example in Figure 7 shows DIR reusing track ID 15 after occlusion. This example illustrates how the pool retains a track ID beyond the lifetime of the native track.

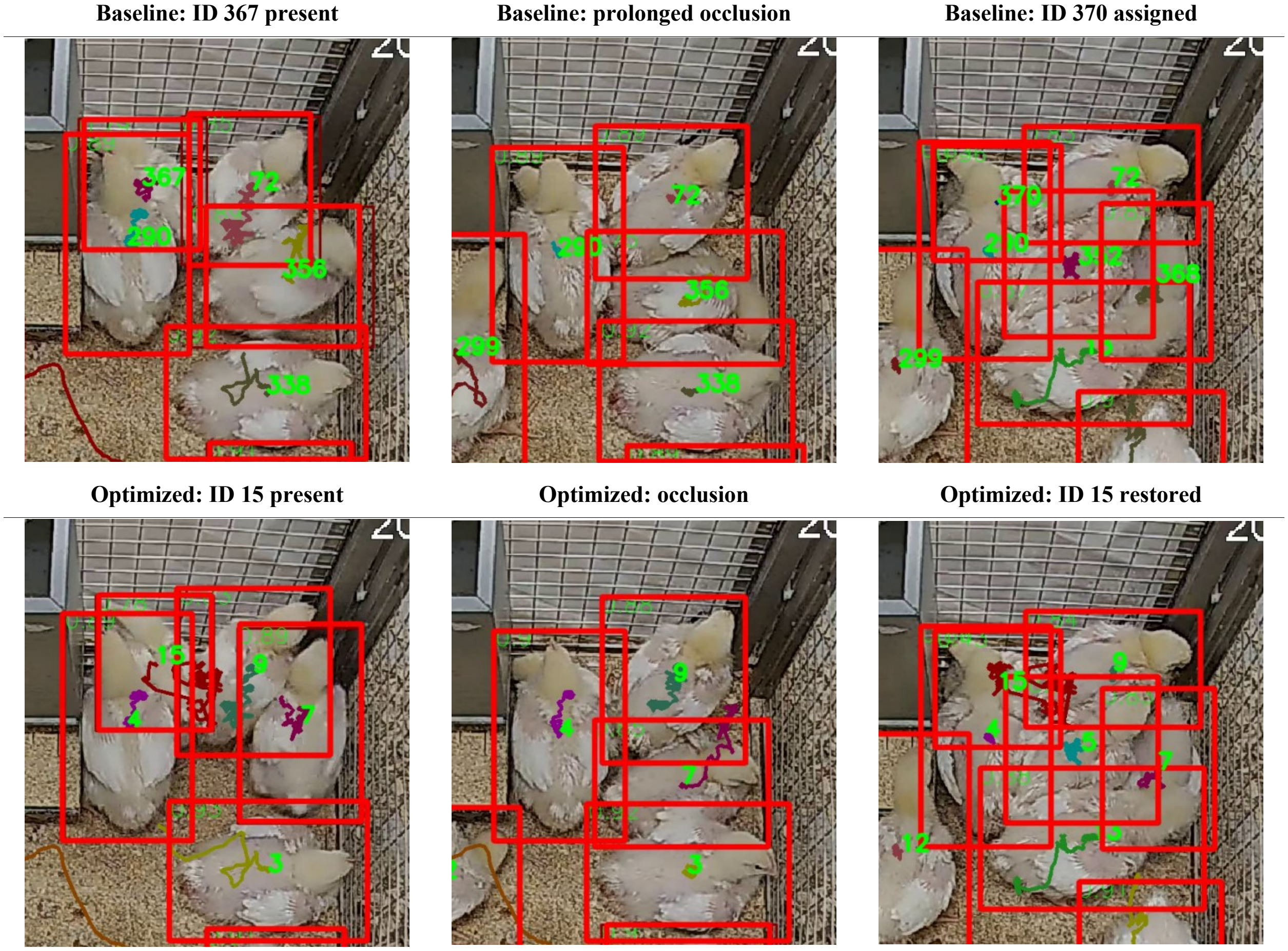

**Figure 7. Fragmentation after prolonged occlusion (upper row) and reconnection with DIR (lower row). The rows show separate examples, each progressing from left to right.**

Figure 8 illustrates the tradeoff between suppressing duplicate detections and retaining overlapping birds. At an NMS IoU threshold of 0.70, suppression removes the lower-right bird. Raising the threshold to 0.80 recovers that bird but retains a duplicate. ADS preserves the recovered detection while removing the surplus candidate.

| NMS IoU 0.70 | NMS IoU 0.80 | NMS IoU 0.80 + detection optimization |
| --- | --- | --- |

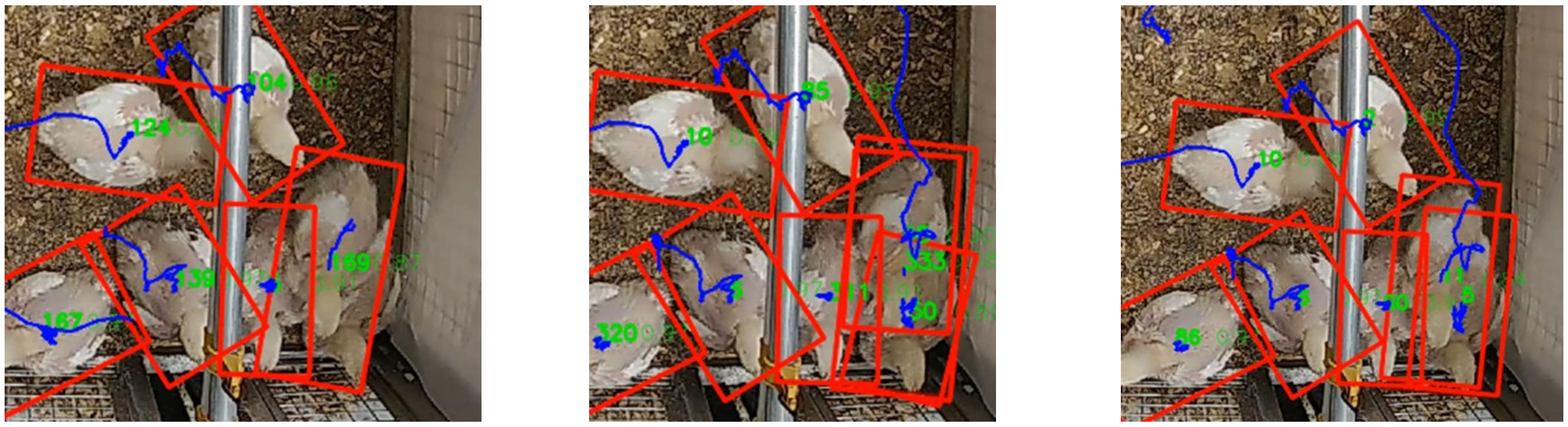

**Figure 8. Candidate retention at NMS IoU thresholds of 0.70 (left) and 0.80 (middle), followed by ADS at 0.80 (right).**

In Figure 1F, pipe occlusion is accompanied by a sharp change in the box shape and angle of a bird tracked as ID 13 (F1–F2). Rotated-IoU association fails, and the unmatched detection receives ID 86 (F3). The separate optimized example in Figure 9 shows continuity of ID 13 through reconnection despite changes in OBB geometry.

| Baseline: ID 13 present | Baseline: OBB changes | Baseline: ID 86 initialized |
| --- | --- | --- |

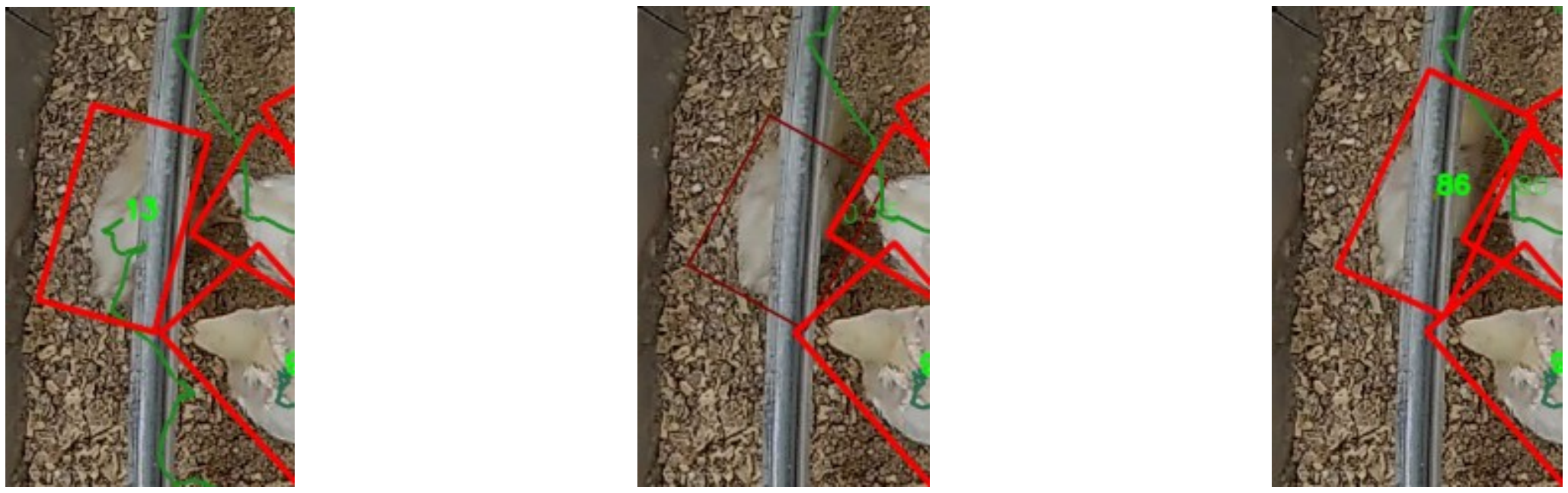

| Optimized: ID 13 present | Optimized: OBB changes | Optimized: ID 13 retained |
| --- | --- | --- |

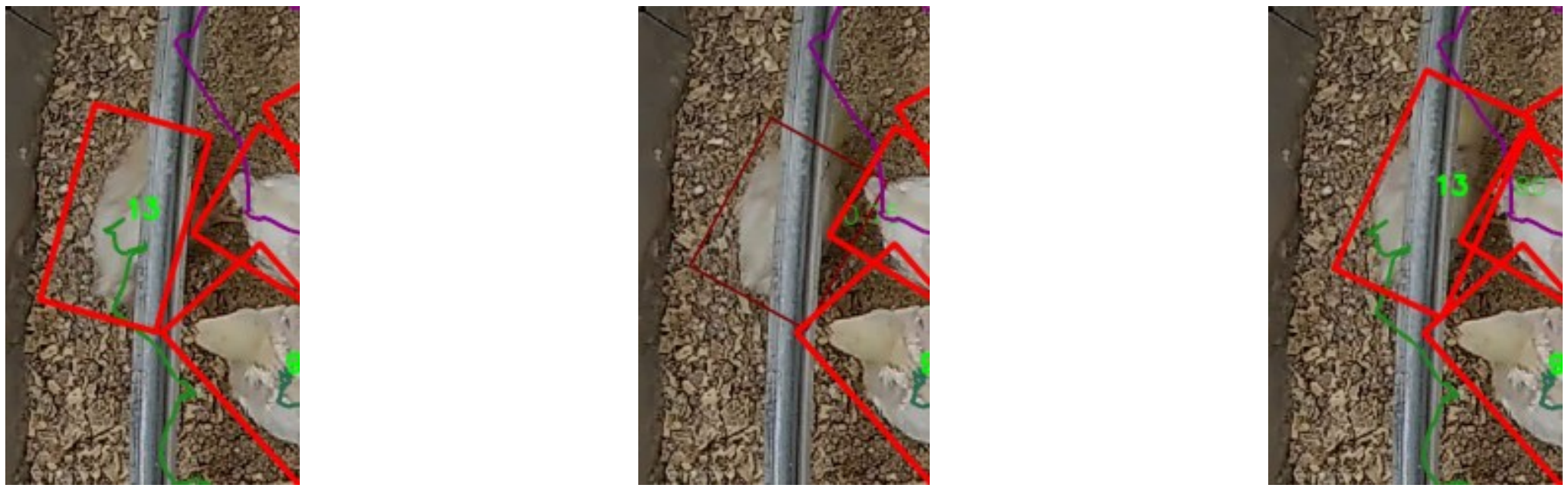

**Figure 9. OBB association failure after changes in scale and angle (upper row) and track ID continuity with DIR (lower row). The rows show separate examples, each progressing from left to right.**

## 4.6 Sampling sensitivity in the eight additional recordings

Across 24 paired comparisons in the UNICAMP clips, mean IDF1 at 1 Hz rose from 0.9272 to 0.9678 with both modules. Nineteen differences were positive, three were zero and two were negative. Both decreases occurred in U01 (Figure 10). After averaging trackers within each clip, seven clips improved and U01 declined by 2.27 percentage points. Omitting one clip at a time left a mean gain of 2.96–4.96 points.

The mean IDF1 gain ranged from 4.045 to 4.055 percentage points across the four sampling intervals (Figure 10). Increasing the interval from 1 to 10 s reduced the mean number of observed ID switches per clip from 10.29 to 4.01 at baseline (61.1%) and from 3.38 to 1.28 with both modules (62.1%). We calculated the percentages from unrounded means across starting offsets, clips and trackers.

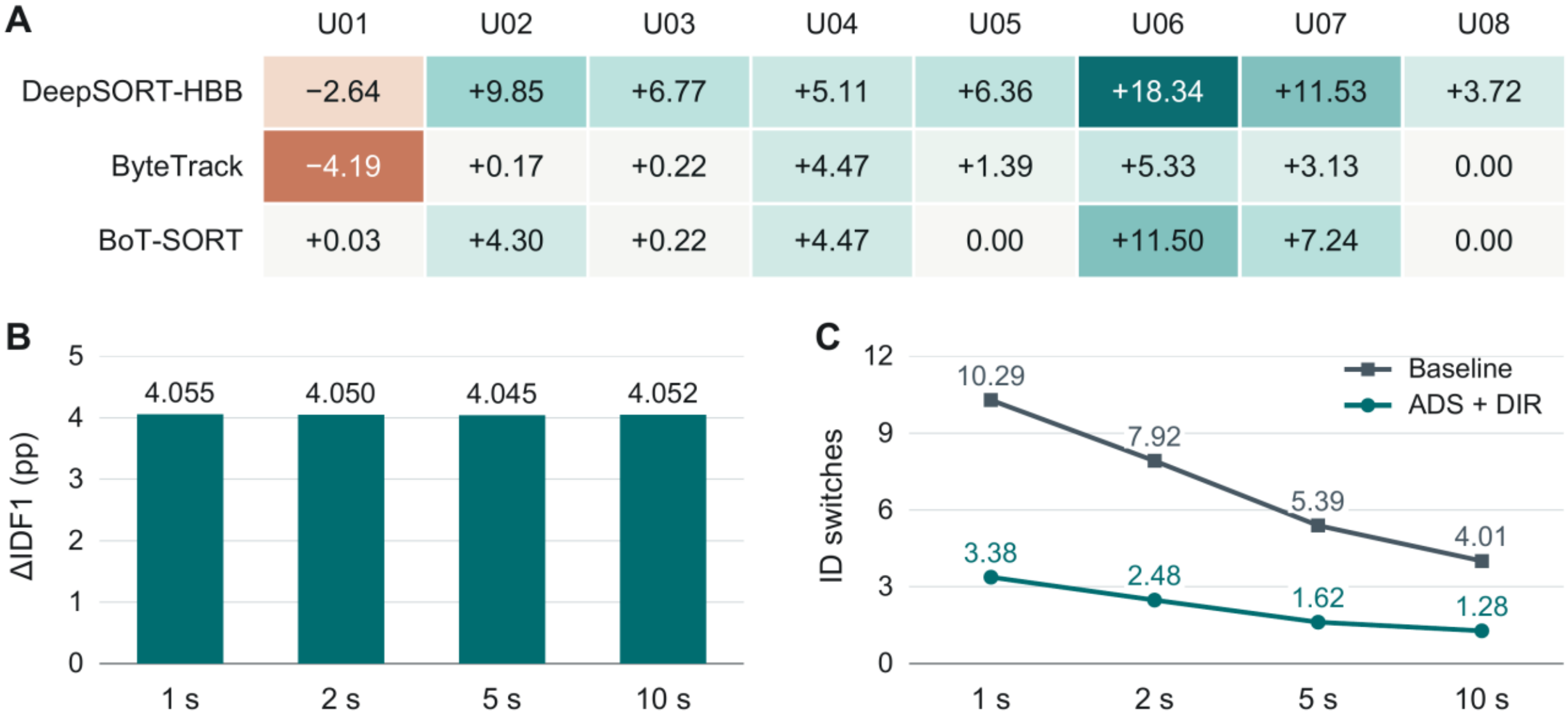

**Figure 10. Effect of sampling interval on tracking in eight UNICAMP clips. (A) Change in IDF1 (ADS + DIR minus baseline, in percentage points) for each clip and tracker at 1 Hz. (B) Mean change in IDF1 and (C) mean number of observed ID switches per clip. At each interval, we averaged over integer-second starting offsets within each clip–tracker pair, then over all 24 pairs (eight clips × three trackers).**

## 4.7 What did the modules change?

Without a preset flock size, ADS initialized the target at frame 45 in all eight clips. Five targets stayed at ten. U03, U06 and U07 changed target 2, 8 and 11 times, respectively. In U06 the initial target was nine and later values ranged from eight to twelve despite a fixed group of ten. ADS_targets lists every update.

Across 43,084 frames, ADS filtered 2,380 (5.52%) and removed 3,445 boxes. The preceding frame’s retained count differed from the current target on 687 of 42,732 frames with a target (1.61%). Of 2,445 frames with a surplus, 65 bypassed selection for this reason (2.66%). Even compatible references could contain mistakes. Of 1,396 annotated frames with a count compatible with the next target, 49 had a false positive or miss. Among the 77 actually used as the reference for filtering the next frame, 32 had such errors.

At the 1,439 annotated times, 76 of the 117 boxes removed by ADS were unmatched and 41 matched a reference. Eleven of the 117 scored at or below 0.30, including two matched boxes. DeepSORT would have excluded these 11 before association. After rematching, detector false positives fell from 139 to 49 and misses rose from 33 to 60. Another box could still match the same bird.

Across the three trackers, DIR alone admitted 255 identities and made 414 transfers. With ADS, DIR admitted 241 and made 105 transfers, on 103 of 129,252 tracker updates. The median gap was two updates in both conditions. The interquartile range was 2–7 updates with DIR alone and 2–6 with both modules. With both modules the longest gap was 157 updates (5.23 s), and 98 of 105 gaps were shorter than one second. The median endpoint distance was 13.0 pixels, and 99 of the 105 distances were at most 100 pixels.

The 105 transfers were concentrated in U06 (66) and U07 (33). U01 had five, U05 had one and the other four clips had none. In 58 cases the stored and temporary tracks had been output together in at least one frame before the transfer, and in 55 of these their boxes overlapped by at least 0.50 IoU at least once. These overlaps are consistent with either two tracks of one bird or tracks of neighboring birds.

We compared identities before and after each transfer in two ways. Only four of the 105 transfers occurred on an annotated frame. Using the nearest annotated frames, the reference identities agreed for 18 isolated transfers and differed for five. Another 43 transfers shared an interval with other transfers and 39 lacked a match at one or both endpoints. Using optical flow for the 47 transfers whose tracks had never been output together, the two sides supported the same bird in 15 cases, different birds in eight and were inconclusive in 24. The two checks share events and references, so they are not independent. Most transfers remain unresolved, and we do not convert these counts into an overall reconnection precision.

In U06, the baseline ID for reference bird 1 changed over one second from 232 to 245 with DeepSORT-HBB and from 5 to 82 with ByteTrack (Figure 11B). With ADS and DIR, both trackers matched ID 8 to bird 1 at frames 2818 and 2848. Bidirectional optical flow suggested that both boxes shifted toward bird 2 at frames 2835–2838. Neither tracker reported ID 8 in the next two frames. At frame 2841, both reassigned ID 8, but only DeepSORT-HBB exported its previous box. In another U06 event the endpoint distance was 184.3 pixels, within the 200-pixel gate, although the surrounding matches suggested a change from bird 2 to bird 3.

DeepSORT-HBB exported the previous box on all 58 of its combined-condition transfers in these clips. We removed the nine annotated times affected by this behavior in either DIR condition from all methods on the same clips. The mean combined gain changed from 4.055 to 4.040 percentage points. This check addresses exported geometry only.

## 4.8 High activity and prolonged occlusion

Supplementary Figure S1 shows detection counts and switches at 1 Hz. In H01, the target briefly rose from 15 to 16 despite a fixed group of 15. Mean IDF1 rose from 0.5530 to 0.8315 (Table 6). Switches fell from 92 to 31 for DeepSORT, 50 to 24 for ByteTrack and 40 to 17 for BoT-SORT. At 47–51 s with both modules, these trackers recorded 16, 14 and 11 switches and 12, 13 and 12 misses, respectively. ByteTrack recorded 1, 2, 3, 3 and 5 switches. At 49 s, 15 detections yielded 14 tracks. Of 74 DIR transfers between the samples at 47 and 51 s (inclusive), only 3 coincided with a reference image. Earlier tracking runs informed annotation, so these gains are illustrative.

At baseline, DeepSORT-HBB assigned five different IDs to reference bird 1 across the five samples from 47 to 51 s (Figure 11A). The ID changed once with ADS alone and once with DIR alone. With both modules, all five samples showed ID 1. The frame log showed that ID 1 was absent at frame 1424. At frame 1425 (48 s), DIR relabeled track 111 as ID 1 and DeepSORT-HBB exported the last box for ID 1 from frame 1423. Video S1 shows the DeepSORT-HBB baseline and ADS + DIR runs side by side at normal speed for the full 60 s of H01.

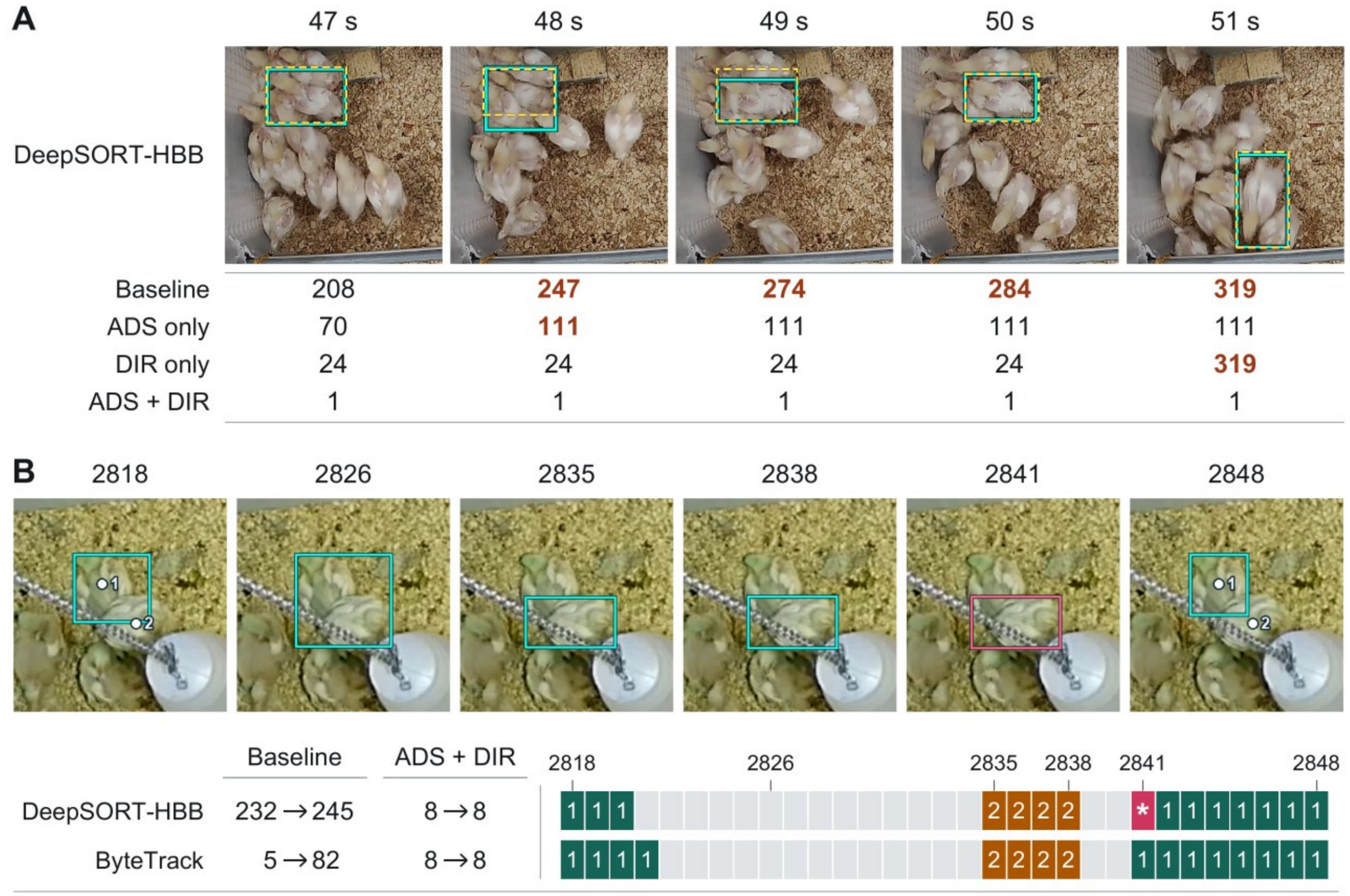

**Figure 11. Tracking at and between 1-Hz samples. (A) In H01, bold IDs mark changes for bird 1 since the preceding sample. Dashed yellow boxes show the reference and cyan boxes the ADS + DIR output. (B) Arrows link the IDs for bird 1 at U06 frames 2818 and 2848. Images show DeepSORT-HBB with both modules. White dots mark annotated centers. Both strips follow ID 8 with ADS and DIR. Digits denote reference birds. We used optical flow to infer matches between samples. Gray marks missing or ambiguous matches. The asterisk denotes the previous box (pink). Panel B adapted from Hübner et al. [33], CC BY 4.0 (https://creativecommons.org/licenses/by/4.0/).**

**Table 6. Mean IDF1 at 1 Hz across three HBB trackers. ΔIDF1 compares both modules with baseline in percentage points (pp). Each case occupies one row and is excluded from the eight-clip mean.**

| Recording set | Baseline | ADS | DIR | ADS + DIR | ΔIDF1 (pp) |
| --- | --- | --- | --- | --- | --- |
| UNICAMP (8 clips) | 0.9272 | 0.9504 | 0.9638 | 0.9678 | +4.055 |
| High activity (H01) | 0.5530 | 0.7388 | 0.7473 | 0.8315 | +27.845 |
| Occlusion (F01) | 0.9805 | 0.9966 | 0.9986 | 0.9980 | +1.748 |

In F01, nine detections at frames 330, 345 and 360 lowered the initial target of ten to nine during occlusion (Supplementary Figure S1B). At 78 s ADS retained nine of ten boxes, removing a match with 0.902 IoU. Counts of ten at frames 2325, 2340 and 2355 restored the target to ten (ADS_targets). At baseline, all three trackers assigned reference bird 1 a new ID after occlusion (Figure 12). All three trackers reassigned ID 10 at 77.13 s with DIR alone and at 78.53 s with both modules (frame 2357), a delay of 42 frames (1.40 s). Video S2 shows the full 80 s of F01 at normal speed in three synchronized ByteTrack panels (baseline, DIR alone and ADS + DIR).

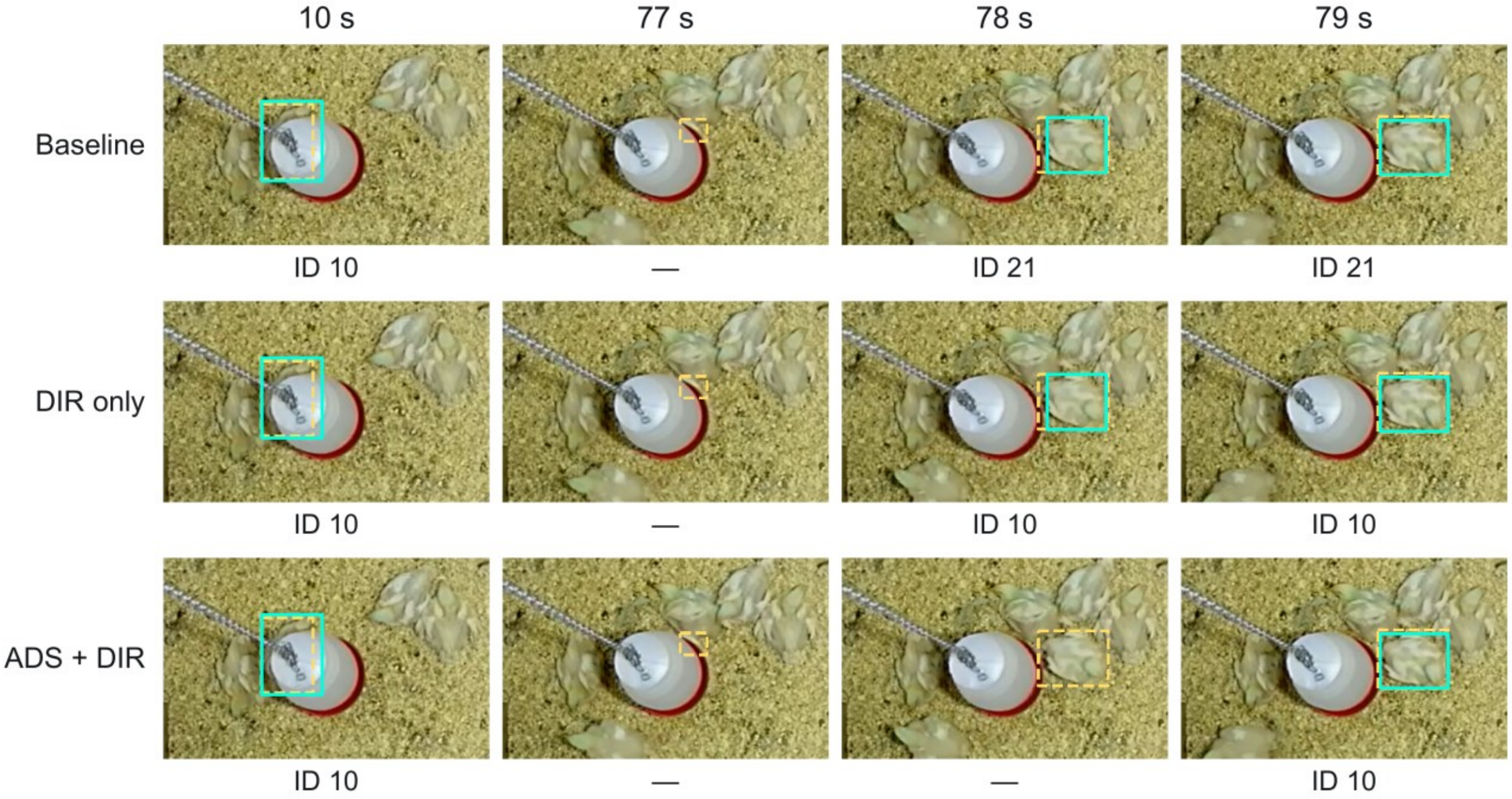

**Figure 12. ByteTrack before and after occlusion by the drinker in F01. Columns show the same region at frames 301, 2311, 2341 and 2371 of the 80 s clip. Dashed yellow boxes mark bird 1 and solid cyan boxes mark matched outputs (IoU $\geq$ 0.50). Below each frame, the label gives the assigned ID or a dash for no match. With ADS, the target rose from 9 to 10 at 78.47 s, two frames before ID 10 returned. Crops and overlays adapted from Hübner et al. [33], CC BY 4.0 (https://creativecommons.org/licenses/by/4.0/).**

With the earlier start, track 10 entered the pool at update 101 and was last observed before the gap at update 321. Starting 10 s later left only 21 updates before the interruption, too few for admission. We scored the same final 70 s using identical detector candidates. With both modules, mean IDF1 was 0.9976 for the earlier start and 0.9961 for the later start. Despite the similar scores, only the earlier start allowed the trackers to reuse ID 10 after occlusion.

# 5. Discussion

## 5.1 Complementary interventions before and after association

Across the six primary videos the strongest evidence for the combined approach was the direction of the paired changes. Each of the four pipelines improved on all six groups. The additional recordings show why that result should be stated conditionally. In U01 two pipelines lost identity consistency after filtering, and in the occlusion example filtering delayed the transfer of the original track ID.

The value of each intervention depends on what the tracker already handles. DIR supplied the larger gain for both DeepSORT geometries. In ByteTrack the larger gain came from ADS. The benefit of adding ADS to DIR also differed. In the primary videos it averaged less than 0.1 points for DeepSORT-OBB, 2.1 for DeepSORT-HBB, 5.1 for BoT-SORT and 7.7 for ByteTrack. In the eight extra clips it averaged 0.4 points across the three trackers. Across the eight extra clips, applying ADS reduced the number of subsequent DIR transfers from 414 to 105. This reduction is compatible with fewer spurious tracks, but removing genuine observations can also change the opportunities for transfer.

## 5.2 Count-guided surplus selection

The target followed a change in visibility in F01 and briefly exceeded the true count in H01. Even when the preceding frame’s retained count matches the target, a duplicate can offset a missed bird. Two anchors near one bird can then favor a duplicate over a genuine detection elsewhere.

In the eight additional clips, filtering reduced false positives from 139 to 49 and increased misses from 33 to 60 at annotated times (Section 4.7). Of the 77 annotated frames used as spatial references, 32 contained errors. This fraction applies only to frames preceding a filtering decision. Checking spatial consistency could help ADS reject unreliable references.

## 5.3 Persistence-based identity memory

A track created late in a recording can enter the pool on the same terms as an earlier track. The F01 comparison shows the practical cost of waiting for persistence. An interruption early in a recording can prevent admission even when the bird is visible again later. The 100-update threshold constrains which identity can return. It does not set the duration of the gap that can be bridged.

DIR retains track IDs beyond the lifetime of the native tracks. It can assign a stored ID to a nearby fragment without predicting the bird’s position throughout the gap. In F01, the track matched to reference bird 1 regained ID 10, but we could not independently verify which bird emerged from complete occlusion. In the eight additional clips, the two tracks had appeared together before 58 of the 105 transfers, and their boxes had overlapped at an IoU of at least 0.50 in 55 of those cases (Section 4.7). DIR may have merged duplicate tracks of one bird or joined tracks of neighboring birds. Overlap alone cannot distinguish these cases.

The distance gate is camera-dependent. It imposes the same 200-pixel limit on short and long gaps, even though a bird can travel farther in a long gap. Two neighbors may easily lie within that radius. The U06 examples motivate adding movement, scale or appearance information and allowing the tracker to leave uncertain fragments unassigned.

## 5.4 Design principles and relevance to poultry monitoring

For poultry monitoring, the intended benefit is a more continuous individual record from which movement and occupancy can be estimated. Neither improved IDF1 nor fewer switches by itself establishes accurate resting time, resource visits, or welfare indicators. Reconnecting the wrong bird could create a plausible-looking but incorrect behavioral history. Downstream validation should therefore assess identity correctness and behavioral measurement error together.

## 5.5 Box geometry

An oriented detector must estimate angle and two side lengths from a contour that may be ambiguous during wing extension or partial occlusion. In the six primary videos, baseline DeepSORT-OBB had higher mean IDF1 but more misses than DeepSORT-HBB (69 versus 47). The two measures address different errors. A comparison of progressively larger, matched training subsets would help establish how geometry affects performance on rare poses. Previous pig-tracking studies illustrate other uses of oriented boxes [26, 27, 28].

## 5.6 Limitations

The six pens were at one site, with two pens recorded per round. Camera geometry, bird age, breed and flock size were the same across rounds. The folds shared training videos, and each evaluation video also served for detector validation. The UNICAMP detector used training frames from the same recordings, two of which show the same group. We therefore lack an independent test of transfer to a new farm.

The historical tracking logs lacked source-frame identifiers for some updates, so we report both alignment conventions. Sparse sampling can hide brief switches even when the mean IDF1 gain is stable. Recomputing switches at each interval and offset measures changes in mean counts (Section 4.6) without identifying missed events. Only four of 105 transfers coincided with 1-Hz annotations. Optical flow depends on texture and reference labels. Most transfers remain unresolved.

F01 tested changes in visibility. We observed no verified entries or exits. We did not test sensitivity to the count-sampling interval, window length, admission age, expiration period or distance threshold. Fixed settings may behave differently at other frame rates or camera scales. The diagnostics in Section 4.7 cover only the eight additional clips. Figures 1 and 3–9 illustrate selected events, often from different sequences. Figures 11 and 12 compare configurations on selected events. Agreement at the sampled times does not establish continuous identity between them. These examples cannot establish a population recovery rate.

## 5.7 Future work

Independent identity markers and dense annotations through occlusions would allow direct estimates of false reconnections and recovery latency. Varying the count-sampling interval, admission age and distance threshold across frame rates and camera scales would test how well these settings transfer between flocks.

# 6. Conclusions

Our prevention–repair framework uses recent detection counts to filter surplus boxes before association and track endpoints to reconnect fragments afterward. In the six primary videos, ADS alone yielded a larger mean IDF1 gain than DIR alone for ByteTrack. DIR yielded the larger gain for both DeepSORT configurations. With both modules, all four pipelines improved on every video. Mean IDF1 gains ranged from 12.50 to 29.43 percentage points across pipelines, and observed ID switches fell by 74% overall. In eight additional clips, the mean IDF1 gain remained near 4.05 percentage points across all four sampling intervals. Both modules work with existing trackers using one overhead view per pen and require neither a preset flock size nor appearance features.

# Declarations

## Funding

The authors declare that financial support was received for the research and publication of this article. This work was partially supported by the U.S. National Science Foundation (Award No. 1830478).

## Declaration of competing interest

The authors declare that they have no known competing financial interests or personal relationships that could have appeared to influence the work reported in this paper.

## Ethics approval

The procedures involving our six original groups were approved by the Oklahoma State University Institutional Animal Care and Use Committee under Protocol #IACUC-23-35, approved on September 29, 2023. We used the publicly archived UNICAMP recordings [33] for secondary analysis.

## Consent for publication

Not applicable.

## Data availability

The original study lists its video and training data at https://doi.org/10.6084/m9.figshare.33085181. The UNICAMP source recordings are available at https://doi.org/10.5281/zenodo.23960761 [33]. The workbook includes frame alignment, fold and clip scores, sampling analyses, intervention records, counts at 1 Hz (Per_second) and individual observed switches (ID_switches).

## CRediT authorship contribution statement

**Taiping Liu:** Conceptualization, Methodology, Software, Investigation, Data curation, Formal analysis, Validation, Visualization, Writing – original draft, Writing – review & editing.

**Guolong Zhang:** Resources, Project administration, Writing – review & editing.

**Guiping Hu:** Methodology, Writing – review & editing.

**Jiaqing Guo:** Investigation, Writing – review & editing.

**Zeyuan Song:** Methodology, Writing – review & editing.

**Yingfan Xu:** Methodology, Writing – review & editing.

**Lizhi Wang:** Conceptualization, Methodology, Resources, Supervision, Project administration, Writing – review & editing.

## Declaration of generative AI and AI-assisted technologies in the manuscript preparation process

The authors used ChatGPT, Codex and Claude to assist with language editing, document preparation, analysis scripts and revision drafting. Codex and Qwen4 assisted in preparing candidate annotations. The tracking references used for supplemental scoring underwent human review. The authors take responsibility for the interpretation and content of the manuscript.

## Appendix A. Error components in the primary comparison

**Table A1. Detection and identity error components, summed over the six videos at image-aligned reference times. Each configuration has 5,490 reference entries.**

| Pipeline | Configuration | FP | FN | IDS | IDTP | IDFP | IDFN |
| --- | --- | ---: | ---: | ---: | ---: | ---: | ---: |
| DeepSORT-HBB | Baseline | 17 | 47 | 360 | 3,120 | 2,340 | 2,370 |
| | ReID | 17 | 47 | 224 | 3,682 | 1,778 | 1,808 |
| | ADS | 7 | 57 | 195 | 3,944 | 1,496 | 1,546 |
| | DIR | 18 | 48 | 87 | 4,615 | 845 | 875 |
| | **ADS + DIR** | **7** | **57** | **75** | **4,723** | **717** | **767** |
| DeepSORT-OBB | Baseline | 112 | 69 | 358 | 3,332 | 2,201 | 2,158 |
| | ReID | 112 | 69 | 268 | 3,508 | 2,025 | 1,982 |
| | ADS | 89 | 77 | 209 | 3,904 | 1,598 | 1,586 |
| | DIR | 112 | 69 | 72 | 4,825 | 708 | 665 |
| | **ADS + DIR** | **89** | **77** | **67** | **4,813** | **689** | **677** |
| ByteTrack | Baseline | 16 | 47 | 153 | 4,102 | 1,357 | 1,388 |
| | ADS | 7 | 57 | 86 | 4,588 | 852 | 902 |
| | DIR | 16 | 47 | 105 | 4,441 | 1,018 | 1,049 |
| | **ADS + DIR** | **7** | **58** | **62** | **4,852** | **587** | **638** |
| BoT-SORT | Baseline | 16 | 47 | 147 | 4,209 | 1,250 | 1,281 |
| | ADS | 7 | 57 | 88 | 4,618 | 822 | 872 |
| | DIR | 16 | 48 | 95 | 4,616 | 842 | 874 |
| | **ADS + DIR** | **7** | **58** | **59** | **4,884** | **555** | **606** |